\documentclass[11pt,a4paper]{article}
\usepackage[margin=1in,headheight=22pt,headsep=6mm,footskip=12mm]{geometry}
\usepackage[T1]{fontenc}
\usepackage{amsmath,amsthm,newtxtext,newtxmath}
\usepackage{microtype,booktabs,fancyhdr,tikz}
\usetikzlibrary{plotmarks}
\usepackage[font=small,labelfont=bf,hypcap=false]{caption}
\definecolor{ink}{HTML}{153749}
\definecolor{teal}{HTML}{006961}
\definecolor{soft}{HTML}{486271}
\definecolor{rust}{HTML}{A1431C}
\usepackage[colorlinks=true,urlcolor=teal,citecolor=teal,linkcolor=teal,
pdftitle={The Convex Hull of Scalar Softmax Attention},pdfauthor={Elena Raikova}]{hyperref}
\renewcommand{\headrule}{\hbox to\headwidth{\color{teal}\leaders\hrule height .45pt\hfill}}
\newtheoremstyle{result}{7pt}{6pt}{\itshape}{}{\bfseries\color{teal}}{.}{.5em}{}
\theoremstyle{result}
\newtheorem{theorem}{Theorem}
\newtheorem{proposition}[theorem]{Proposition}
\newtheorem{lemma}[theorem]{Lemma}
\newtheorem{corollary}[theorem]{Corollary}
\DeclareMathOperator{\conv}{conv}
\newcommand{\TV}{\operatorname{TV}}
\newcommand{\R}{\mathbb R}
\renewenvironment{abstract}{%
  \par\small\vspace{9pt}
  {\centering\bfseries Abstract\par}\smallskip
  \setlength{\parskip}{3pt}\setlength{\parindent}{0pt}%
}{\par}
\begin{document}
\thispagestyle{plain}
\begingroup\centering
{\fontsize{23}{26}\selectfont\color{ink}\bfseries The Convex Hull of Scalar Softmax Attention\par}
\vspace{2.5mm}
{\large Elena Raikova}\\[1pt]
Independent Researcher\\[1pt]
24 December 2026\par
\endgroup
\begin{abstract}
\noindent
Which attention tables can be represented by mixtures of scalar softmax heads? We answer this for a fixed input, assuming full visibility, no score bias, and convex mixture weights shared across rows. The closed convex hull is a rational polytope generated by tables whose rows are uniform on all keys or on sets from two inclusion chains whose unions are disjoint. Finite-parameter mixtures fill exactly its relative interior. This finite description can fail once the heads are constrained. For two or more queries, fixing the key order makes the hull nonsemialgebraic from eight keys onward, and tying queries to keys does so from four tokens onward. We also determine when a sublinear number of heads suffices. At any fixed mean row total variation tolerance in $(0,1)$, the worst-case number of heads needed to approximate a table in the unrestricted hull is $o(m)$ if and only if $n=o(\log^2 m)$, where $n$ and $m$ are the numbers of queries and keys.

The same geometry gives lower bounds on the output error of a proposed replacement. On 72 text windows in one BERT Mini layer with fixed projected values, replacing one head by any scalar mixture costs over 22\% mean relative output error, even if the other heads reroute. For another head, the mean errors are 14.69\% with four fitted scalar components and 13.13\% with a single fitted width-four head. Neither design dominates in general. We construct two eight-token targets with the same fixed projected values such that each design realizes one exactly and must incur over 20\% relative output error on the other.
\end{abstract}
\section{Introduction}
Suppose we replace an attention head by an average of heads with just one
query and one key coordinate each. If the fit is poor, should we add more
heads, try a different optimizer, or give up on this particular replacement?

Consider two heads in layer 2 of BERT Mini, each with 64 query and key
coordinates. We freeze the layer input, values and output projection,
then replace the attention probabilities of one head at a time.
Figure~\ref{fig:decision} measures relative Frobenius error in the \emph{whole}
attention output, before the residual connection and layer normalization.

\begingroup\centering\smallskip
\begin{tikzpicture}[x=.177cm,y=.116cm,font=\small\sffamily]
\foreach \y in {10,15,20,25,30,35}{
 \draw[soft!22] (-1,\y)--(78,\y);
 \node[anchor=east,text=soft] at (-1,\y){\footnotesize \y\%};}
\draw[ink!70,dashed] (-1,20)--(78,20);
\foreach \x in {25,52}{\draw[soft!45] (\x,10)--(\x,35);}
\node[anchor=base,text=ink] at (11.5,6.2){Alice};
\node[anchor=base,text=ink] at (38.5,6.2){Pride and Prejudice};
\node[anchor=base,text=ink] at (65.5,6.2){Sherlock Holmes};
\draw[rust] plot[only marks,mark=*,mark size=1.16pt] coordinates {(0,29.034) (1,29.580) (2,28.946) (3,26.557) (4,28.818) (5,24.644) (6,28.310) (7,27.513) (8,28.359) (9,29.777) (10,31.133) (11,28.666) (12,29.310) (13,27.565) (14,30.505) (15,28.013) (16,28.479) (17,24.148) (18,29.852) (19,30.734) (20,29.984) (21,29.787) (22,28.949) (23,28.090) (27,26.136) (28,30.254) (29,29.979) (30,29.456) (31,30.171) (32,27.502) (33,30.843) (34,29.572) (35,30.310) (36,30.396) (37,26.627) (38,30.532) (39,30.267) (40,29.407) (41,26.541) (42,31.595) (43,30.468) (44,30.045) (45,30.810) (46,28.615) (47,29.027) (48,26.922) (49,23.605) (50,28.860) (54,27.364) (55,30.969) (56,31.173) (57,30.767) (58,32.089) (59,29.565) (60,32.168) (61,27.790) (62,30.973) (63,29.548) (64,29.129) (65,28.166) (66,32.231) (67,31.301) (68,29.962) (69,31.703) (70,29.449) (71,28.512) (72,28.840) (73,29.849) (74,33.083) (75,30.959) (76,23.505) (77,31.970)};
\draw[soft] plot[only marks,mark=triangle*,mark size=1.45pt] coordinates {(0,21.889) (1,22.117) (2,21.817) (3,19.737) (4,20.991) (5,18.454) (6,21.064) (7,20.075) (8,21.143) (9,23.003) (10,23.571) (11,21.178) (12,22.060) (13,20.647) (14,22.625) (15,21.224) (16,21.378) ([xshift=-1.62pt]17,19.388) (18,22.245) (19,23.131) (20,23.136) (21,21.762) (22,21.902) (23,21.132) (27,19.507) (28,22.813) (29,22.873) (30,22.713) (31,22.968) (32,21.000) (33,23.057) (34,22.050) (35,23.110) (36,22.998) (37,20.436) (38,23.274) (39,22.567) (40,22.053) (41,20.198) (42,23.431) (43,23.361) (44,22.603) (45,23.256) (46,21.582) (47,21.707) (48,20.199) (49,18.507) (50,21.391) (54,20.659) (55,23.311) (56,23.556) (57,22.960) (58,24.337) (59,22.905) (60,24.041) (61,21.231) (62,23.521) (63,22.370) (64,22.144) (65,21.240) (66,24.528) (67,23.736) (68,22.631) (69,23.755) (70,22.168) (71,21.391) (72,21.659) (73,22.638) (74,25.295) (75,23.076) ([xshift=-1.62pt]76,17.663) (77,24.484)};
\draw[teal] plot[only marks,mark=square*,mark size=1.12pt] coordinates {(0,15.082) (1,17.065) (2,13.200) (3,13.796) (4,13.021) (5,13.406) (6,13.153) (7,13.708) (8,14.948) (9,14.933) (10,12.564) (11,12.527) (12,12.479) (13,11.362) (14,13.912) (15,15.054) (16,17.788) ([xshift=1.62pt]17,20.273) (18,16.153) (19,14.821) (20,12.191) (21,13.072) (22,14.853) (23,15.431) (27,14.640) (28,14.472) (29,11.775) (30,10.997) (31,12.922) (32,11.967) (33,12.683) (34,13.974) (35,12.618) (36,15.530) (37,16.836) (38,14.732) (39,15.475) (40,12.368) (41,13.131) (42,13.567) (43,15.272) (44,13.836) (45,14.330) (46,13.329) (47,14.627) (48,13.243) (49,15.946) (50,15.382) (54,12.530) (55,17.839) (56,15.724) (57,13.229) (58,16.404) (59,15.306) (60,19.239) (61,18.090) (62,16.781) (63,14.748) (64,15.404) (65,15.427) (66,14.612) (67,13.831) (68,16.214) (69,13.815) (70,17.511) (71,16.736) (72,13.970) (73,16.307) (74,14.950) (75,18.055) ([xshift=1.62pt]76,18.035) (77,14.307)};
\node[anchor=base,text=rust] at (11.5,37.8){\(\bullet\) Head 1, alone};
\node[anchor=base,text=soft] at (38.5,37.8){\(\blacktriangle\) Head 1, others may adapt};
\node[anchor=base,text=teal] at (65.5,37.8){\(\blacksquare\) Head 4, fitted};
\end{tikzpicture}

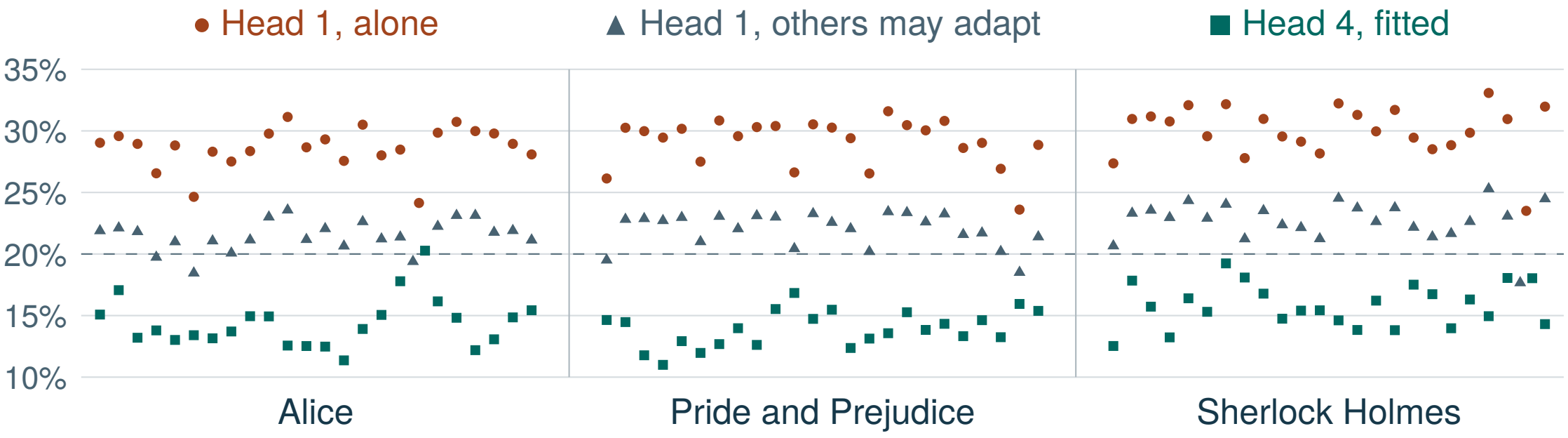
\captionof{figure}{Columns show 64-token windows 81--104 in order for each book.
Circles and triangles give lower bounds for \emph{every} scalar mixture replacing head 1.
Squares show the error of a four-component fit for head 4. The dashed line marks
20\%. Close pairs in Alice 98 and Holmes 103 are offset horizontally.}
\label{fig:decision}\par\endgroup\smallskip

\noindent\textbf{Head 1.} Even an unlimited mixture fitted separately on
each input costs more than \(23.5\%\) on every window if only this head
changes. Giving the other three heads complete freedom to reroute still
leaves a lower bound above \(20\%\) on 66 of the 72 windows.

\smallskip
\noindent\textbf{Head 4.} Four scalar components fitted once on earlier windows
stay below \(20\%\) on 71 inputs and reach \(20.27\%\) on the remaining one.
An ordinary width-four head meets the budget on all 72 windows
(Table~\ref{tab:choice}).

\smallskip
A single choice of parameters suffices to show that a replacement works.
To certify failure we need a bound that holds for every choice, however
many heads we allow.

\newpage
\subsection{From score rank to the geometry of mixtures}
A scalar head assigns score \(q_i k_j\) to key \(j\) in row \(i\).
Although every \(2\times2\) minor of the score matrix vanishes, the
attention table can have full rank. Indeed, on a square table with
\(q_i=i-1\) and distinct keys, the exponential weights before row
normalization form a Vandermonde matrix in \(e^{k_j}\).

The scalar scores do restrict which columns can win. A positive
query picks the largest key and a negative query the smallest, so at
most two columns can ever win outright. Each head in a mixture can
choose its own pair, which suggests averaging rules that use two labels.

Already with three keys, a row without a strict winner spoils this idea.
Take \(k=(-1,0,1)\) and \(q=(-t,0,t)\). As \(t\) grows, the outer rows
concentrate on opposite ends while the middle row stays uniform.
The sum of the three column maxima tends to \(1+1/3+1=7/3\), although
for a deterministic rule using two labels it is at most two and convexity
preserves that bound under averaging.

For me, much of the pleasure of working on this problem came from the way
one small calculation suggested the next. Here the uniform row is the clue
that we should keep track of the sets of keys that can share the mass.

We let each head choose its own real queries and keys, with full visibility
and no score bias. The same convex weights mix the heads in every row.
Taking the closure allows arbitrarily accurate approximation, which we
distinguish from exact realization at finite parameters.

\begin{center}
\small
\begin{tabular}{@{}lll@{}}
\toprule
Constraint on each mixture & Rational polytope & Not semialgebraic\\
\midrule
Free queries and keys & All \(n,m\) & Never\\
Prescribed order across heads, \(n\ge2\) & \(m\le7\) & \(m\ge8\)\\
Identical queries and keys, \(n=m\) & \(m\le3\) & \(m\ge4\)\\
\bottomrule
\end{tabular}
\captionof{table}{Closed hulls with unrestricted parameters, \(n\) queries and \(m\) keys. A prescribed order allows different spacings.
The tied model permits different key orders in different heads.}\label{tab:main}
\end{center}

\noindent\textbf{1. A finite description.}
Theorem~\ref{thm:scalar-trace} eliminates key spacings from the description
of the closed hull. Each generator uses one ordering of the keys and one cut
shared by all rows. A row is uniform on a prefix to the left of the cut, a
suffix to its right, or all keys (Figure~\ref{fig:chains}). Mixtures with finite
parameters fill exactly the relative interior of this hull.

\smallskip
\noindent\textbf{2. Two transitions in the geometry.}
A common order prevents interior keys from passing one another, while
tying \(q=k\) prevents us from moving one query alone. Table~\ref{tab:main}
gives the first size at which each constraint rules out even a finite
description by polynomial inequalities
(Theorems~\ref{thm:seven}, \ref{thm:eight} and \ref{th:ob}).

\smallskip
\noindent\textbf{3. The cost of approximation.}
On the original \(m\) keys, a sublinear number of heads suffices in the worst
case at any fixed mean row total variation (TV) tolerance in \((0,1)\) exactly when
\(n=o(\log^2 m)\) (Theorem~\ref{thm:sublinear}). With several keys per value,
one head suffices for positive tables, although the choice of queries can
make this prohibitively expensive (Sections~\ref{sec:split} and~\ref{sec:stress}).

If the affected keys carry similar values, even a large routing error
may barely change the output. Section~\ref{sec:app} derives the bounds in
Figure~\ref{fig:decision} by carrying the restrictions through both linear maps.

\begin{center}
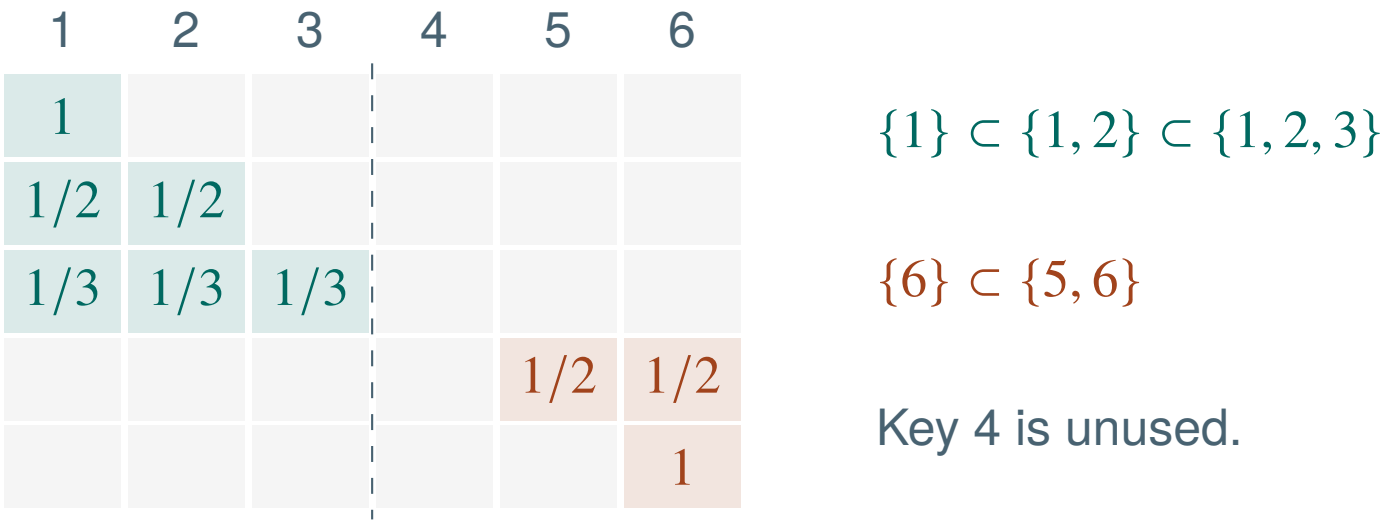

\begin{tikzpicture}[x=.82cm,y=.58cm,font=\small]
 \foreach \i in {1,...,6} {
  \node[font=\small\sffamily,text=soft] at (\i,1){\i};
  \foreach \j in {1,...,5} {\fill[black!4] (\i-.47,.5-\j+.03) rectangle (\i+.47,1.5-\j-.03);}
 }
 \foreach \i/\j/\p in {1/1/1,1/2/{1/2},2/2/{1/2},1/3/{1/3},2/3/{1/3},3/3/{1/3}}{
 \fill[teal!14] (\i-.47,.5-\j+.03) rectangle (\i+.47,1.5-\j-.03);
 \node[text=teal] at (\i,1-\j){\(\p\)};}
 \foreach \i/\j/\p in {5/4/{1/2},6/4/{1/2},6/5/1}{
 \fill[rust!14] (\i-.47,.5-\j+.03) rectangle (\i+.47,1.5-\j-.03);
 \node[text=rust] at (\i,1-\j){\(\p\)};}
 \draw[soft,dashed] (3.5,.6)--(3.5,-4.6);
 \node[text=teal,anchor=west] at (7.4,-.2) {\(\{1\}\subset\{1,2\}\subset\{1,2,3\}\)};
 \node[text=rust,anchor=west] at (7.4,-1.9) {\(\{6\}\subset\{5,6\}\)};
 \node[text=soft,anchor=west,font=\small\sffamily] at (7.4,-3.6) {Key 4 is unused.};
\end{tikzpicture}
\captionof{figure}{A vertex with five query rows and six keys. Blank entries are zero.
The cut separates the two chains. The singleton rows force the endpoints in any
convex decomposition.}\label{fig:chains}
\end{center}

\newpage
\subsection{Scope and related work}
\paragraph{Score rank.}
Bhojanapalli et al.~\cite[Theorem~1]{bhoj} ask which positive tables
a single dot-product attention head \cite{vaswani} can realize on a
given input. With freely chosen queries and keys, taking logarithms
recovers the scores up to row constants \cite{yang}, so the least
possible score rank is the rank of the matrix of row-centered log
probabilities. Once we average the heads, the logarithm acts on a sum.
The rank test then describes the cost of realizing that average as a
single head and tells us little about its components.

Demeter et al.~\cite{demeter} show how an interior embedding limits the
probability of a word under softmax. The middle of three scalar keys
has just this disadvantage. Although no column has to stay in the interior
when keys move between heads, simultaneous requests for \emph{different}
columns still face a common constraint (Section~\ref{sec:copy}).

\paragraph{Shared weights and key order.}
The context-dependent gates in mixtures of softmaxes \cite{yang} explain
why we require shared weights. Free gates could realize any table in the
limit by assigning one head to each column and using the target row
probabilities as gates. Lim et al.~\cite[Sec.~4.4]{lim} average attention
matrices with a shared value projection, and Yao et al.~\cite{thin} use
narrow selectors with wider values.
Sharing a numerical key vector, as in scalar multi-query attention
\cite{shazeer}, implies a common order, which still permits different
spacings in our model. Courtois et al.~\cite{courtois} study tied projections
empirically. Our output bounds allow a fixed signed projection and keep
the layer input fixed.

\paragraph{Ordered probabilities and statistical models.}
Both the decomposition of a decreasing probability mass function into
uniform prefixes and the reciprocal rank bound are classical
\cite[Sec.~1]{jw}. Comparative-probability constraints yield related
uniform extreme distributions \cite{miranda}. Since these decompositions
apply to individual rows, we still need the compatibility conditions of
Theorem~\ref{thm:test} to handle opposite orientations together.

With category intercepts set to zero, the ordered stereotype model
\cite[Sec.~2]{stereo} has the same row parametrization after normalizing
a nonconstant score vector to range from zero to one. Its mixture formulation
shares that vector across components, whereas our heads may vary all the
spacings. In related log-bilinear association models
\cite[Sec.~3]{goodman}, column effects change the problem.
In fact scores \(T(2ij-j^2)\) select \(j=i\) in the limit. More generally,
replacing \(i\) by an arbitrary requested label yields every deterministic map.
Saito \cite[Prop.~2]{saito} obtains a relative-interior result for mixed logit
across varying menus with common utilities. Here the menu is fixed and the
utilities vary by a scalar multiplier across rows.

\paragraph{Geometry and certification.}
The facial description of supports in exponential families \cite{rauh}
assumes fixed sufficient statistics, whereas both factors vary here.
Our three-key example separates the scalar hull from simulation with
two output labels and shared randomness \cite[Theorem~15]{cubitt}.
Convex softmax bounds \cite{wei} and attention certificates under input
perturbations \cite{ataei} address a different uncertainty. We fix the
input and vary the entire collection of scalar heads.

Deleting full rows leaves at most two disjoint nested blocks in each
generator, related to lonesum decomposable matrices \cite{kamano}.
The fixed-order coupling in Theorem~\ref{thm:test} uses common thresholds,
as in the representation of order polytopes by filters \cite{stanley}.

\paragraph{Repeated values and aggregation.}
Uniform splitting is a congruent embedding \cite{lebanon,montufar},
and summing subclasses is familiar from distillation \cite{muller}.
We use the same aggregation rule as Xu, Alon and Neubig \cite[Sec.~4.2]{xu},
who sum the probabilities of multiple embeddings of a word.
Identical keys contribute a log-count correction \cite[Eq.~(1)]{bolya}.
In contrast to token splits that preserve content and position \cite{du},
our copies share a value but may have different keys. Section~\ref{sec:split}
relates the number of keys needed to equal-weight quadrature.
\section{The closed hull with independent scalar queries and keys}
\label{sec:scalar-trace}
There are \(n\ge1\) queries and \(m\ge2\) keys, with full visibility. Write
\[
 A(q,k)_{ij}=\frac{\exp(q_i k_j)}{\sum_{\ell=1}^m \exp(q_i k_\ell)},
 \qquad
 \mathcal H_{n,m}=\{A(q,k):q\in\mathbb R^n,\ k\in\mathbb R^m\}.
\]
Set \(\mathcal P_{n,m}=\overline{\operatorname{conv}\mathcal H_{n,m}}\).
For nonempty \(S\subseteq[m]\), write \(u_S\) for the probability row
uniform on \(S\). To form a matrix in \(\mathcal D_{n,m}\), order the keys
and cut the list into two nonempty parts. Each row \(u_S\) uses all keys,
a nonempty prefix of the first part or a nonempty suffix of the second.
Equivalently, the proper supports form at most two inclusion chains
with disjoint unions.

The usual decomposition of a monotone row into uniform prefixes or
suffixes \cite{jw} leaves open how to coordinate the rows.
For \(k=(0,1,2)\) and \(q=\pm\log 2\), the rows \((4,2,1)/7\) and
\((1,2,4)/7\) use \(\{1,2\}\) and \(\{2,3\}\), respectively, each with
weight \(2/7\). Independent draws can select both sets at once, yet
no ordering and cut can accommodate them since they overlap without
either containing the other.
\begin{theorem}\label{thm:scalar-trace}
For every \(n,m\) as above,
\[
 \mathcal P_{n,m}=\operatorname{conv}\mathcal D_{n,m}.
\]
Furthermore, \(\operatorname{conv}\mathcal H_{n,m}=\operatorname{relint}\mathcal P_{n,m}\). Its affine hull is the space of matrices with row sums one.
\end{theorem}
The key step is that at a maximizing limit of single heads for a linear
functional, with keys normalized to \([0,1]\), doubling any finite
limiting query preserves its contribution. This is surprising even for
three keys, since for fixed \((0,1/3,1)\) the middle probability
\(1/(e^{-t/3}+1+e^{2t/3})\) peaks strictly at \(t=-\log 2\).
Once we optimize the keys too, a loss on doubling even one query
would force a positive Hessian trace at a maximum. Iterating the equality
lets us set all finite queries to zero, leaving only the two endpoint
groups where independent draws are safe.
\begin{proof}
\textbf{Constructing the dictionary.}
Give the first part sign \(-1\) and the second part sign \(+1\). In each part number the keys by \(a=1,2,\ldots\) from the outer endpoint towards the cut. For \(T>1\) give key \(a\) on side \(\sigma\) the value \(\sigma(T^{m+1}-T^a)\). A row requesting the first \(r\) keys from that endpoint uses query \(\sigma T^{-r-1/2}\). After subtracting the common term \(T^{m+1-r-1/2}\), the logits on its side become \(-T^{a-r-1/2}\). They tend to zero on the requested keys and to \(-\infty\) on the other keys. All opposite-side logits after subtraction tend to \(-\infty\). A zero query gives the full uniform row. This constructs every dictionary matrix as a limit of single heads.

\textbf{Maximizing a linear functional.}
For fixed real coefficients \(c_{ij}\), the maximum of \(\ell(P)=\sum_{i,j}c_{ij}P_{ij}\) over \(\mathcal P_{n,m}\) equals its maximum over the compact set \(\overline{\mathcal H_{n,m}}\). Choose a sequence of single heads converging to a maximizer. If all keys coincide along a subsequence, the full uniform matrix is optimal. Otherwise we can shift the minimum to zero and divide by the key range, multiplying the queries by that range to preserve the probabilities. Pass to a subsequence with a common key order, limiting keys \(x_j\in[0,1]\) with minimum zero and maximum one, and limiting queries \(t_i\in[-\infty,\infty]\).

Write \(F=\{i:|t_i|<\infty\}\). Rows with \(t_i=-\infty\) are supported on the group of keys at \(x_j=0\), and those with \(t_i=+\infty\) on the group at \(x_j=1\). This follows from logit differences across a positive limiting gap. Keep each endpoint group intact, and make every interior key a separate group, even if several interior limits coincide. Denote the groups by \(G_g\), their sizes by \(w_g\), and their key values by \(x_g\). For row \(i\) put \(c_{ig}^*=w_g^{-1}\sum_{j\in G_g}c_{ij}\). For a vector \(y\) of group locations define
\[
 Z(t,y)=\sum_g w_g e^{t y_g},\qquad
 p_g(t,y)=\frac{w_g e^{t y_g}}{Z(t,y)},\qquad
 f_i(t,y)=\sum_g p_g(t,y)c_{ig}^* .
\]

\textbf{A free neighborhood of the group locations.}
For arbitrary finite replacements \(s_i\), \(i\in F\), and all \(y\) sufficiently close to \(x=(x_g)_g\), we can hold the rows outside \(F\) fixed in the limit while the rows in \(F\) contribute \(\sum_{i\in F}f_i(s_i,y)\). To do so, add \(y_g-x_g\) to every normalized key in group \(G_g\), leaving divergent queries unchanged and replacing each finite query by \(s_i\). Divergent rows retain their limiting probabilities because each endpoint group stays strictly separated from the other groups and all key differences within it are unchanged. Since the new keys need no normalization and interior keys may change order, the neighborhood is open in all group variables.

Call a finite tuple \(s=(s_i)_{i\in F}\) optimal if replacement at \(y=x\) preserves the original maximum. The tuple of finite limits is optimal. For \emph{every} optimal tuple, each \(f_i(s_i,x)\) maximizes \(f_i(t,x)\) over \(t\in\mathbb R\), by independent row replacement. Also \(y\mapsto\sum_{i\in F}f_i(s_i,y)\) has a local maximum at \(x\).

\textbf{The Hessian trace and query doubling.}
Fix any such tuple. For one row abbreviate \(t=s_i\), \(p_g=p_g(t,x)\), \(f=f_i(t,x)\), \(r_g=p_g(c_{ig}^*-f)\), and \(Z(t)=Z(t,x)\). Then \(\sum_g r_g=0\). Applying the standard softmax derivative identities \cite{daun} gives
\[
 \partial_{y_g} f_i=t r_g,\quad
 \partial_{y_g}^2 f_i=t^2(1-2p_g)r_g,\quad
 \Delta_y f_i=-2t^2\sum_g p_g r_g .
\]
The last sum has the exact decomposition
\[
 \sum_g p_g r_g=
 \frac{Z(2t)}{Z(t)^2}\bigl(f_i(2t,x)-f\bigr)
 +\frac1{Z(t)}\sum_g(w_g-1)e^{t x_g}r_g .
\]
To obtain this identity, split \(w_g e^{t x_g}\) in \(p_g\) into \(e^{t x_g}\) and \((w_g-1)e^{t x_g}\). Row optimality makes the first term on the right nonpositive. Only endpoint groups can have \(w_g>1\) in the second term, and their group averages are the limits of \(f_i(t',x)\) as \(t'\to\pm\infty\). Since neither limit exceeds \(f\), each such \(r_g\le0\).

Each row Laplacian is therefore nonnegative, yet their sum is nonpositive at the local maximum, so each vanishes. For \(t\ne0\) both nonpositive terms must vanish individually, giving \(f_i(2t,x)=f_i(t,x)\), which also holds at \(t=0\). Thus \(2s\) is optimal at the same \(x\) with the same divergent rows. Because the neighborhood argument and trace calculation apply again to this tuple, \(2^a s\) is optimal for every integer \(a\ge0\) and every finite row retains its individual value throughout.

\textbf{Reduction to uniform rows.}
For each nonzero \(s_i\), the exponential sum
\[
 \sum_g w_g(c_{ig}^*-f_i(s_i,x)) e^{t x_g}
\]
vanishes at all \(t=2^a s_i\). After grouping equal exponents, any nonzero coefficients would force a dominant term along this sequence, with the largest remaining exponent for \(s_i>0\) or the smallest for \(s_i<0\). The sum therefore vanishes identically, so \(f_i(0,x)=f_i(s_i,x)\) and every finite row can be replaced by the full uniform row.

The divergent rows are monotone in the original common order of keys. A decreasing probability row \(v_1\ge\cdots\ge v_d\) on the first \(d\) keys has the expansion
\[
 v=\sum_{a=1}^d a(v_a-v_{a+1})u_{\{1,\ldots,a\}},
 \qquad v_{d+1}=0 .
\]
Reverse the order for the other endpoint. The two endpoint groups are disjoint, so every simultaneous choice of these prefixes and suffixes is in the dictionary. Taking the product of the row mixtures yields a maximizer in its convex hull. Equality of maxima for every \(\ell\) proves the claimed hull identity by separation.

\textbf{Finite heads.}
The dictionary contains every deterministic map using at most two columns. These maps affinely span the space with row sums one because we can change a single row of a constant map to any other column. Their average, the full uniform matrix by permutation symmetry, therefore lies in the relative interior. If a linear functional is maximized by a finite head, the argument above with no divergent rows shows that the uniform matrix also maximizes it, so the functional is constant on the affine hull. Hence all finite heads and their convex mixtures lie in the relative interior. Conversely, enclose a relative interior point strictly inside a simplex of full relative dimension in the polytope. Approximating its vertices by finite mixtures preserves the strict positivity of the point's barycentric coordinates for sufficiently close approximations, giving an exact finite mixture.
\end{proof}

\subsection{The irredundant list of vertices}
\begin{proposition}\label{prop:scalar-vertices}
The vertices of \(\mathcal P_{n,m}\) are the constant deterministic maps and the dictionary matrices with no full-support row and two nonempty chains on disjoint sides, each with a singleton as its least support. With \(\left\{\begin{smallmatrix}a\\b\end{smallmatrix}\right\}\) denoting a Stirling number of the second kind, their number is
\[
 m+\binom m2
 \sum_{t=2}^{\min(n,m)}(t-1)!\,t!\,
 \left\{\begin{matrix}n\\t\end{matrix}\right\}
 \left\{\begin{matrix}m-1\\t-1\end{matrix}\right\}.
\]
\end{proposition}
\begin{proof}
Vertices must belong to the dictionary. Fix a compatible ordering and cut. Any full uniform row may be split between the two cut parts with weights proportional to their sizes, so a vertex has no such row. If the least support of one chain has size at least two, replace all its occurrences together by a singleton sampled uniformly from that support. Every realization still admits two chains, since all larger supports on that side contain the chosen singleton. This is a nontrivial convex decomposition.

If just one chain remains and it has at least two distinct levels, let \(A\subsetneq B\) be the last two supports. Replace all occurrences of \(u_B\) together by \(u_A\) with probability \(|A|/|B|\), or by \(u_{\{j\}}\) with probability \(1/|B|\) for each \(j\in B\setminus A\). Each latter choice creates a disjoint singleton chain, giving another nontrivial decomposition. A single level with singleton support is a constant deterministic map, hence extreme.

Conversely, let the two singleton rows be \(e_a^\top,e_b^\top\). In any convex decomposition into dictionary matrices, each positive-weight component must preserve these rows and every zero entry. The singleton supports must be on opposite sides. For a target row with support \(S\) on the side of \(a\), each component row is supported in \(S\), excludes \(b\), and therefore includes \(a\) in its support. Its entry at \(a\) is at least \(1/|S|\). Since the mean attains equality, every component uses the whole support \(S\) uniformly. The same holds on the other side, proving extremality.

For the count, choose the two singleton labels and order the sides by those labels. With \(t\) distinct supports there are \(t-1\) choices of the two positive chain lengths. Assigning the \(n\) rows onto the \(t\) specified levels gives \(t!\left\{\begin{smallmatrix}n\\t\end{smallmatrix}\right\}\) choices. The remaining \(m-2\) key labels enter at one of the \(t-2\) growth steps or stay unused. Each growth step must receive a label. Adjoin one distinguished label to the unused class, partition the \(m-1\) labels into \(t-1\) nonempty classes, and order the other classes among the growth steps. This gives \((t-2)!\left\{\begin{smallmatrix}m-1\\t-1\end{smallmatrix}\right\}\) choices. The two chains are recovered from their singleton labels, so no vertex is counted twice.
\end{proof}
\subsection{A quick obstruction to copying}\label{sec:copy}
The dictionary is finite but large. A cheaper test asks how much probability
the rows can assign to distinct keys, with each key counted only once.
For any \(s\) columns \(J\), let \(c_j=\max_i P_{ij}\) and
\(H_k=\sum_{a=1}^k1/a\), with \(H_0=0\). Then every \(P\in\mathcal P_{n,m}\) satisfies
\begin{equation}\label{eq:harmonic}
 \sum_{j\in J} c_j\le B_s,\qquad B_s=H_{\lfloor s/2\rfloor}+H_{\lceil s/2\rceil}.
\end{equation}
Indeed, sort the selected keys in a single head. For a key of rank \(a\) at least
\(\min(a,s+1-a)\) selected keys have no smaller logit, whatever the sign
of the query. Apply the reciprocal rank bound \cite{jw}, sum and use convexity.
This argument also works with row-dependent masks if all selected keys are visible
in every tested row. The full characterization in Theorem~\ref{thm:scalar-trace}
assumes full visibility. For fixed keys and free queries the column maxima are
closely related to attention sensitivity \cite{chen}. For a full-support input law the
logarithm of the sum of all column maxima is maximal leakage \cite{issa}.

For \(s\le\min(n,m)\) and distinct rows \(i_j\) assigned to \(j\in J\),
the requirements \(P_{i_jj}\ge y_j\ge0\) are feasible in the closed hull
exactly when \(\sum_{a=1}^k y_a^\downarrow\le B_k\) for all \(k\le s\).
Indeed, split the labels as evenly as possible across the two chains.
Request each nonempty prefix from its endpoint in a distinct row,
placing unused labels at the cut. This realizes every permutation of
\((1/\lceil a/2\rceil)_{a=1}^s\) on the requested entries. Weak majorization
\cite{moa} gives the claimed downward closure of their convex hull.

Summing the required entries and averaging over cyclic assignments
gives a best worst-row TV of \(1-B_s/s\) for \(s\) distinct copy
requests, about \(0.873\) for \(s=64\).

For any row-stochastic target \(R\), an inequality \(\langle C,P\rangle\le b\) on the hull gives
\begin{equation}\label{eq:tv}
 \frac1n\sum_i\TV(R_i,P_i)
 \ge \frac{(\langle C,R\rangle-b)_+}
 {n\max_i(\max_j C_{ij}-\min_j C_{ij})},
 \qquad \TV(p,r)=\tfrac12\sum_j|p_j-r_j|,
\end{equation}
when the denominator is positive. Split each row difference into its positive
and negative parts to obtain the inequality. Section~\ref{sec:app} develops
this test for repeated requests and projected outputs.

\section{A common order of the keys}\label{sec:order}
Let \(\mathcal O_{n,m}\) denote the closed hull when every head respects
\(k_1\le\cdots\le k_m\), with ties allowed. Using this order in
Theorem~\ref{thm:scalar-trace} and varying the cut gives a dictionary whose
convex hull \(\mathcal B_{n,m}\) lies in \(\mathcal O_{n,m}\).
Together the column permutations of \(\mathcal B_{n,m}\) generate
\(\mathcal P_{n,m}\) by convex mixing. With the order fixed and at least
two queries, the dictionary remains exact through seven keys and fails at eight.

\subsection{A two-row test for the finite construction}
For a probability row \(p\), set
\[
 a_j(p)=j(p_j-p_{j+1})_+,\qquad
 b_j(p)=(m-j)(p_{j+1}-p_j)_+,\qquad 1\le j<m ,
 \quad z_+=\max(z,0).
\]
Define
\[
 M(p)=\sum_{j=1}^{m-1}(a_j(p)+b_j(p)),\qquad
 L_s(p)=\sum_{j=s}^{m-1}a_j(p),\qquad
 R_s(p)=\sum_{j=1}^{s-1}b_j(p).
\]

\begin{theorem}[A linear-time test]\label{thm:test}
A row-stochastic matrix \(P\) with rows \(p_i\) lies in \(\mathcal B_{n,m}\) exactly when
\begin{equation}\label{eq:test}
 \max_i M(p_i)\le1,\qquad
 \max_i L_s(p_i)+\max_i R_s(p_i)\le1\qquad(2\le s\le m-1).
\end{equation}
The test costs \(O(nm)\) arithmetic operations. A failure is witnessed by at most two rows.
\end{theorem}
\begin{proof}
In a dictionary matrix with cut \(h\in\{1,\ldots,m-1\}\), a prefix of length
\(j\) has only \(a_j=1\) and a suffix starting at \(j+1\) has only \(b_j=1\),
while the uniform row has all these quantities zero. Thus
\(L_s(p_i)\le\mathbf 1_{\{h\ge s\}}\) and \(R_s(p_i)\le\mathbf 1_{\{h<s\}}\),
which give the inequalities for mixtures by convexity.

Conversely, the identity
\begin{equation}\label{eq:decomp}
 p=\sum_{j=1}^{m-1}\left(a_j(p)u_{[j]}+b_j(p)u_{\{j+1,\ldots,m\}}\right)
      +(1-M(p))u_{[m]}
\end{equation}
follows by matching consecutive differences and total mass.
To couple these decompositions, use one uniform draw \(U\) on \((0,1)\)
for every row. Lay out intervals of lengths \(a_j\) from the left in
\emph{decreasing} order of \(j\) and of lengths \(b_j\) from the right in
\emph{increasing} order. By the first test they fit, leaving the remaining
interval for the full uniform row. A prefix of length at least \(s\) requires
\(U\le\max_i L_s(p_i)\), while a suffix starting at position at most \(s\)
requires \(U\ge1-\max_i R_s(p_i)\). By the second test both can occur only
at interval endpoints, so the longest selected prefix and suffix almost surely
admit a common cut. Taking expectations in \eqref{eq:decomp} gives \(P\),
and cumulative sums in both directions give the claimed cost.
\end{proof}

\begin{corollary}[A linear program for arbitrary orders]\label{cor:LP}
There is a linear extended formulation for \(\mathcal P_{n,m}\) of size
\(O(m!\,nm)\). In particular its size is linear in the number of queries for fixed \(m\).
\end{corollary}
\begin{proof}
Use one nonnegative matrix per order, with common row sum \(\lambda\) for that matrix.
Impose \eqref{eq:test} in that order with right side \(\lambda\).
Replace each positive part by an auxiliary variable bounded below by zero and its argument,
and each maximum by a variable dominating its entries. All these variables can be
taken at their lower bounds. Require the matrices to sum to \(P\) and their weights to
sum to one. Cumulative sums may be represented recursively using one variable per partial sum. Dividing positive-weight matrices by their weights gives precisely a mixture
of the permuted \(\mathcal B_{n,m}\). An order and its reverse give identical sets.
\end{proof}

\subsection{Exactness through seven keys}
\begin{theorem}\label{thm:seven}
For every \(n\ge1\) and \(2\le m\le7\), \(\mathcal O_{n,m}=\mathcal B_{n,m}\).
\end{theorem}
\begin{proof}
Constant keys give uniform rows, so assume \(0=x_1\le\cdots\le x_m=1\)
after normalization. Monotonicity gives \(M(p)\le1\) by telescoping.
The key at position \(s\) will divide the available mass between the two
orientations, since for every \(2\le s<m\) we claim
\[
 L_s(p)\le1-x_s,\qquad R_s(p)\le x_s .
\]
For a decreasing row with weights \(e^{-t x_j}\), \(t>0\), write
\(a=t x_s\), \(b=t(1-x_s)\), \(z=e^{-a}\), \(w=e^{-a-b}\).
Telescoping gives
\[
 L_s(p)= s p_s+\sum_{j=s+1}^{m-1}p_j-(m-1)p_m
 \le\frac{(m-1)(z-w)}{1+(m-2)z+w}
 =\frac{(m-1)(1-e^{-b})}{e^a+m-2+e^{-b}}.
\]
Indeed, decreasing the weights at positions \(2,\ldots,s-1\) to \(z\)
reduces only the denominator. Increasing those at \(s+1,\ldots,m-1\)
to \(z\) adds the same quantity to numerator and denominator of a ratio
at most one. Since the expression is nondecreasing in \(m\),
Lemma~\ref{lem:seven} bounds it by \(b/(a+b)=1-x_s\).
For an increasing row, reversing the order and replacing \(x_j\) by
\(1-x_{m+1-j}\) gives the bound on \(R_s\). In both cases the opposite
term vanishes, so Theorem~\ref{thm:test} applies to all rows together.
Convexity and closedness of \(\mathcal B_{n,m}\) extend the inclusion
to the closed hull.
\end{proof}

\begin{lemma}\label{lem:seven}
For \(a,b\ge0\) with \(a+b>0\),
\[
 \frac{6(1-e^{-b})}{e^a+5+e^{-b}}\le \frac{b}{a+b}.
\]
\end{lemma}
\begin{proof}
For \(b=0\) both sides vanish. For \(b>0\), write \(k(b)=6(1-e^{-b})/b\)
so the desired inequality becomes \(ak(b)-e^a+1\le7e^{-b}\).
Maximizing the left side over \(a\ge0\) gives
\[
 H(b)=K\log K-K+1,\qquad K=\max(1,k(b)).
\]
Since \(K=1\) for \(b\ge6\), it remains to treat \(0<b<6\). Put
\[
 W=5+2b+b^2/2+b^3/12+b^4/120,\quad Q=6+bW,\quad U=6(1+W).
\]
The power series for \((6-b)e^b\) equals \(Q\) through degree six and
has negative coefficients thereafter. Thus \(e^{-b}\ge(6-b)/Q\),
and \(K\le U/Q\) since \(U-Q=(6-b)W\).
For \(v\ge1\), \(v\log v-v+1\) is increasing and bounded above by
\[
 B(v)=\frac{(v-1)^2(v+5)}{6(v+1)} .
\]
Indeed the difference and its derivative vanish at one, and its second derivative is
\((v-1)^3(v+3)/(3v(v+1)^3)\ge0\).
To prove \(H(b)\le7e^{-b}\) it suffices to show \(B(U/Q)\le7(6-b)/Q\),
equivalently
\[
 P=42Q(U+Q)-(6-b)W^2(U+5Q)\ge0.
\]
For a direct polynomial certificate, expand
\[
 P-\tfrac b2(4-b^3)^2-\tfrac{b^3}2(10-b^2)^2-\tfrac{b^3}8(8-b^3)^2.
\]
All coefficients are positive, so adding back the squares gives the claim.
\end{proof}

\subsection{Eight keys force a nonsemialgebraic boundary}
A semialgebraic set is defined by a finite Boolean combination of polynomial
equalities and inequalities over the reals. Projections preserve this class by
the Tarski--Seidenberg theorem \cite{bcr}. Thus a nonsemialgebraic set has no
exact finite linear or semidefinite lift.

\begin{theorem}\label{thm:eight}
For \(n\ge2,\ m\ge8\), the closed hull \(\mathcal O_{n,m}\) has a
nonsemialgebraic two-dimensional linear image. The same image map works for
every subset of the hull containing all single heads respecting the order.
\end{theorem}
\begin{proof}
Projection onto two rows gives exactly \(\mathcal O_{2,m}\), since queries in
the other rows are free. Denote the two probability rows by \(p,r\).
Use four entries to form the two linear coordinates
\[
 L(p)=(m-1)(p_{m-1}-p_m),\qquad R(r)=(m-1)(r_2-r_1).
\]
For \(w>0\) maximize \(wL(p)+R(r)\).

\smallskip\noindent\textbf{A single moving interior key value.}
Fix normalized keys and write \(x=x_{m-1}\), \(y=x_2\le x\).
The optimal signs are nonpositive for the first row and nonnegative for
the second, since the other signs give a nonpositive contribution.
At a fixed nonpositive first query the difference in \(L\) can only
increase if we raise the middle keys to \(x\), reducing the denominator.
By reflection the analogous bound for \(R\) uses middle keys at \(y\).
The resulting bounds are \(f(x)\) and \(f(1-y)\le f(1-x)\) respectively,
where \(f\) below decreases since each quotient increases with \(e^{-tx}\).
Both suprema can be approached together for keys \((0,x,\ldots,x,1)\).
Consequently the support value is
\begin{equation}\label{eq:support}
 \max_{0\le x\le1}\{w f(x)+f(1-x)\},\qquad
 f(x)=\sup_{t\ge0}\frac{(m-1)(e^{-tx}-e^{-t})}
                                {1+(m-2)e^{-tx}+e^{-t}} .
\end{equation}

\smallskip\noindent\textbf{Interior maximizers.}
We have \(f(0)=1,\ f(1)=0\). Continuity at zero follows by first choosing
\(t\) large and then \(x\) small. At one, \(e^{-tx}-e^{-t}\le(1-x)t e^{-tx}\)
tends uniformly to zero. For \(0<x<1\) the maximum is positive and occurs
at the unique \(t>0\) satisfying
\begin{equation}\label{eq:stationary}
 u^{1-x}+(m-1)(1-x)u=x,\qquad u=e^{-t}.
\end{equation}
Indeed the objective vanishes at zero and at infinity, and differentiation
gives this equation with a strictly increasing left side as a function of \(u\in(0,1)\).
By the analytic implicit function theorem the optimizer depends analytically on \(x\), and \(f'(x)<0\) by differentiating
at the optimum. At \(x=1/2\) one obtains \(e^{t/2}=1+\sqrt m\) and
\[
 f(1/2)=\frac{m-1}{m+2\sqrt m}>\frac12\qquad(m\ge8).
\]
For a rational witness take queries \(\mp2\log4\) and keys
\((0,\tfrac12,\ldots,\tfrac12,1)\). The rows are
\((16,4,\ldots,4,1)/(4m+9)\) and its reversal, giving
\(L(p)+R(r)=6(m-1)/(4m+9)>1\). Already for \(m=8\) this is \(42/41\).

On a small closed interval of positive length around \(w=1\), the support value
exceeds \(\max(1,w)\). Both terms must contribute positively and every
maximizing \(x\) is interior. Each \(x\) can be optimal for at most one such
weight, since \(w f'(x)=f'(1-x)\).

\smallskip\noindent\textbf{The planar boundary.}
The maximizing pairs \((w,x)\) form a compact set by continuity, so their
\(x\)-coordinates stay in a compact subinterval of \((0,1)\).
There are infinitely many such \(x\), since each works for at most one \(w\).
Every point \((f(x),f(1-x))\) so obtained comes from a single finite
ordered head and lies on a supporting line. It belongs to the boundary of
the indicated planar image even for a nonconvex intermediate family.

If this image were semialgebraic, some nonzero polynomial \(P\) would vanish
on its boundary. Indeed, take the product of the nonzero polynomials in a
defining formula. Away from their zeros all signs are locally constant.
By real analyticity and the interior accumulation point we would have
\(P(f(x),f(1-x))=0\) for every \(0<x<1\).

As \(x\downarrow0\), \eqref{eq:stationary} gives
\[
 (x/m)^{1/(1-x)}\le u\le \frac{x}{(m-1)(1-x)}.
\]
Thus \(u=\Theta(x)\) and
\[
 A=1-f(x)=\frac{1-u^x+mu}{1+(m-2)u^x+u}
 \sim \frac{x\log(1/x)}{m-1},\qquad B=f(1-x)=\Theta(x).
\]
The last estimate follows by taking \(t=1\) for a lower bound and using
\((m-1)xt e^{-(1-x)t}\) as a uniform upper bound before maximizing.
In \(P(1-A,B)\) take a nonzero monomial of least total degree, breaking ties
by largest degree in \(A\). Its magnitude dominates all other terms as
\(x\downarrow0\), a contradiction. Projection preserves semialgebraicity,
so the original families are nonsemialgebraic as well.
\end{proof}

With one query the ordered hull is the convex hull of uniform prefixes
and suffixes for every \(m\), by monotonicity and the construction in
Theorem~\ref{thm:scalar-trace}. The transition
at eight keys therefore requires two queries. The unrestricted hull stays
polyhedral because optimizing sequences may rearrange interior keys,
precisely the variation used in the Hessian argument.

\paragraph{Two entries and two linear contrasts.}
For single heads alone, the same image is nonsemialgebraic already at
\(m\ge3\). Every pair \((f(x),f(1-x))\), \(0<x<1\), is attained and
Pareto maximal by the preceding bounds and strict monotonicity, so the
same endpoint argument excludes a polynomial boundary.
Two individual entries in different rows of the closed ordered hull,
however, always project to a rectangle. Maximizing each entry calls for
the shortest prefix or suffix containing its column. These choices can
be made nested or disjoint by breaking a middle tie consistently.
An endpoint singleton avoiding the specified column gives zero, so all
four corners are feasible. Two entries in one row give a polygon by the
one-query result.

\paragraph{A common order chosen for each target.}
If one may choose an order for the entire target and then must keep it fixed across
heads, the feasible set is a union of column permutations of \(\mathcal O_{n,m}\).
It need not be convex. On three keys let \(e_j\) be the point mass at \(j\)
and \(v=(e_2+e_3)/2\). The row lists \((e_1,e_2,v)\) and \((e_1,v,e_3)\)
are dictionary matrices in orders \(132\) and \(123\), respectively.
Their midpoint gives each column more than \(1/2\) in some row. In every
fixed order, the middle key receives at most \(1/2\) in every row of every
head, so this midpoint has no common order.

\begin{center}
\begin{tikzpicture}[x=11.5cm,y=1cm,font=\small]
\foreach \i/\lab in {-2/0.98,-1/0.99,0/1.00,1/1.01,2/1.02}{
 \draw[soft!18] (0,\i*.79)--(1,\i*.79);
 \node[left,text=soft] at (0,\i*.79){\lab};}
\draw[soft!70,dashed] (0,0)--(1,0);
\draw[soft!50] (0,-2.25)--(1,-2.25);
\foreach \x/\lbl in {0/0,0.25/0.25,0.5/0.50,0.75/0.75,1/1}{
 \node[below,text=soft] at (\x,-2.25){\lbl};}
\node[text=soft] at (.5,-3.06){Common middle key value \(x\)};
\node[text=soft] at (.5,2.56){\(f(x)+f(1-x)\)};
\draw[teal,line width=1.1pt, densely dashed] plot coordinates {
(0.00,0.000000)
(0.01,-0.308905) (0.02,-0.466911) (0.03,-0.579632) (0.04,-0.667528) (0.05,-0.739682)
(0.06,-0.801105) (0.07,-0.854895) (0.08,-0.903104) (0.09,-0.947157) (0.10,-0.988074)
(0.11,-1.026602) (0.12,-1.063294) (0.13,-1.098564) (0.14,-1.132722) (0.15,-1.165998)
(0.16,-1.198561) (0.17,-1.230532) (0.18,-1.261996) (0.19,-1.293006) (0.20,-1.323592)
(0.21,-1.353764) (0.22,-1.383516) (0.23,-1.412832) (0.24,-1.441683) (0.25,-1.470033)
(0.26,-1.497842) (0.27,-1.525061) (0.28,-1.551642) (0.29,-1.577531) (0.30,-1.602673)
(0.31,-1.627015) (0.32,-1.650501) (0.33,-1.673075) (0.34,-1.694684) (0.35,-1.715274)
(0.36,-1.734796) (0.37,-1.753199) (0.38,-1.770438) (0.39,-1.786468) (0.40,-1.801248)
(0.41,-1.814740) (0.42,-1.826908) (0.43,-1.837721) (0.44,-1.847150) (0.45,-1.855172)
(0.46,-1.861763) (0.47,-1.866909) (0.48,-1.870593) (0.49,-1.872808) (0.50,-1.873547)
(0.51,-1.872808) (0.52,-1.870593) (0.53,-1.866909) (0.54,-1.861763) (0.55,-1.855172)
(0.56,-1.847150) (0.57,-1.837721) (0.58,-1.826908) (0.59,-1.814740) (0.60,-1.801248)
(0.61,-1.786468) (0.62,-1.770438) (0.63,-1.753199) (0.64,-1.734796) (0.65,-1.715274)
(0.66,-1.694684) (0.67,-1.673075) (0.68,-1.650501) (0.69,-1.627015) (0.70,-1.602673)
(0.71,-1.577531) (0.72,-1.551642) (0.73,-1.525061) (0.74,-1.497842) (0.75,-1.470033)
(0.76,-1.441683) (0.77,-1.412832) (0.78,-1.383516) (0.79,-1.353764) (0.80,-1.323592)
(0.81,-1.293006) (0.82,-1.261996) (0.83,-1.230532) (0.84,-1.198561) (0.85,-1.165998)
(0.86,-1.132722) (0.87,-1.098564) (0.88,-1.063294) (0.89,-1.026602) (0.90,-0.988074)
(0.91,-0.947157) (0.92,-0.903104) (0.93,-0.854895) (0.94,-0.801105) (0.95,-0.739682)
(0.96,-0.667528) (0.97,-0.579632) (0.98,-0.466911) (0.99,-0.308905) (1.00,0.000000)
};
\fill[teal] (.50,-1.873547) circle [radius=2pt];
\node[fill=white,inner sep=1.5pt,text=teal] at (.50,-1.04) {\(m=7\)};
\draw[rust,line width=1.1pt] plot coordinates {
(0.00,0.000000)
(0.01,-0.121925) (0.02,-0.118093) (0.03,-0.078585) (0.04,-0.020778) (0.05,0.047624)
(0.06,0.122371) (0.07,0.200833) (0.08,0.281263) (0.09,0.362447) (0.10,0.443510)
(0.11,0.523812) (0.12,0.602873) (0.13,0.680333) (0.14,0.755921) (0.15,0.829433)
(0.16,0.900717) (0.17,0.969664) (0.18,1.036195) (0.19,1.100259) (0.20,1.161825)
(0.21,1.220879) (0.22,1.277423) (0.23,1.331467) (0.24,1.383033) (0.25,1.432148)
(0.26,1.478845) (0.27,1.523165) (0.28,1.565147) (0.29,1.604836) (0.30,1.642280)
(0.31,1.677523) (0.32,1.710615) (0.33,1.741603) (0.34,1.770533) (0.35,1.797452)
(0.36,1.822405) (0.37,1.845433) (0.38,1.866579) (0.39,1.885882) (0.40,1.903378)
(0.41,1.919101) (0.42,1.933082) (0.43,1.945351) (0.44,1.955931) (0.45,1.964845)
(0.46,1.972113) (0.47,1.977749) (0.48,1.981766) (0.49,1.984173) (0.50,1.984975)
(0.51,1.984173) (0.52,1.981766) (0.53,1.977749) (0.54,1.972113) (0.55,1.964845)
(0.56,1.955931) (0.57,1.945351) (0.58,1.933082) (0.59,1.919101) (0.60,1.903378)
(0.61,1.885882) (0.62,1.866579) (0.63,1.845433) (0.64,1.822405) (0.65,1.797452)
(0.66,1.770533) (0.67,1.741603) (0.68,1.710615) (0.69,1.677523) (0.70,1.642280)
(0.71,1.604836) (0.72,1.565147) (0.73,1.523165) (0.74,1.478845) (0.75,1.432148)
(0.76,1.383033) (0.77,1.331467) (0.78,1.277423) (0.79,1.220879) (0.80,1.161825)
(0.81,1.100259) (0.82,1.036195) (0.83,0.969664) (0.84,0.900717) (0.85,0.829433)
(0.86,0.755921) (0.87,0.680333) (0.88,0.602873) (0.89,0.523812) (0.90,0.443510)
(0.91,0.362447) (0.92,0.281263) (0.93,0.200833) (0.94,0.122371) (0.95,0.047624)
(0.96,-0.020778) (0.97,-0.078585) (0.98,-0.118093) (0.99,-0.121925) (1.00,0.000000)
};
\fill[rust] (.50,1.984975) circle [radius=2pt];
\node[fill=white,inner sep=1.5pt,text=rust] at (.50,1.15) {\(m=8\)};
\end{tikzpicture}

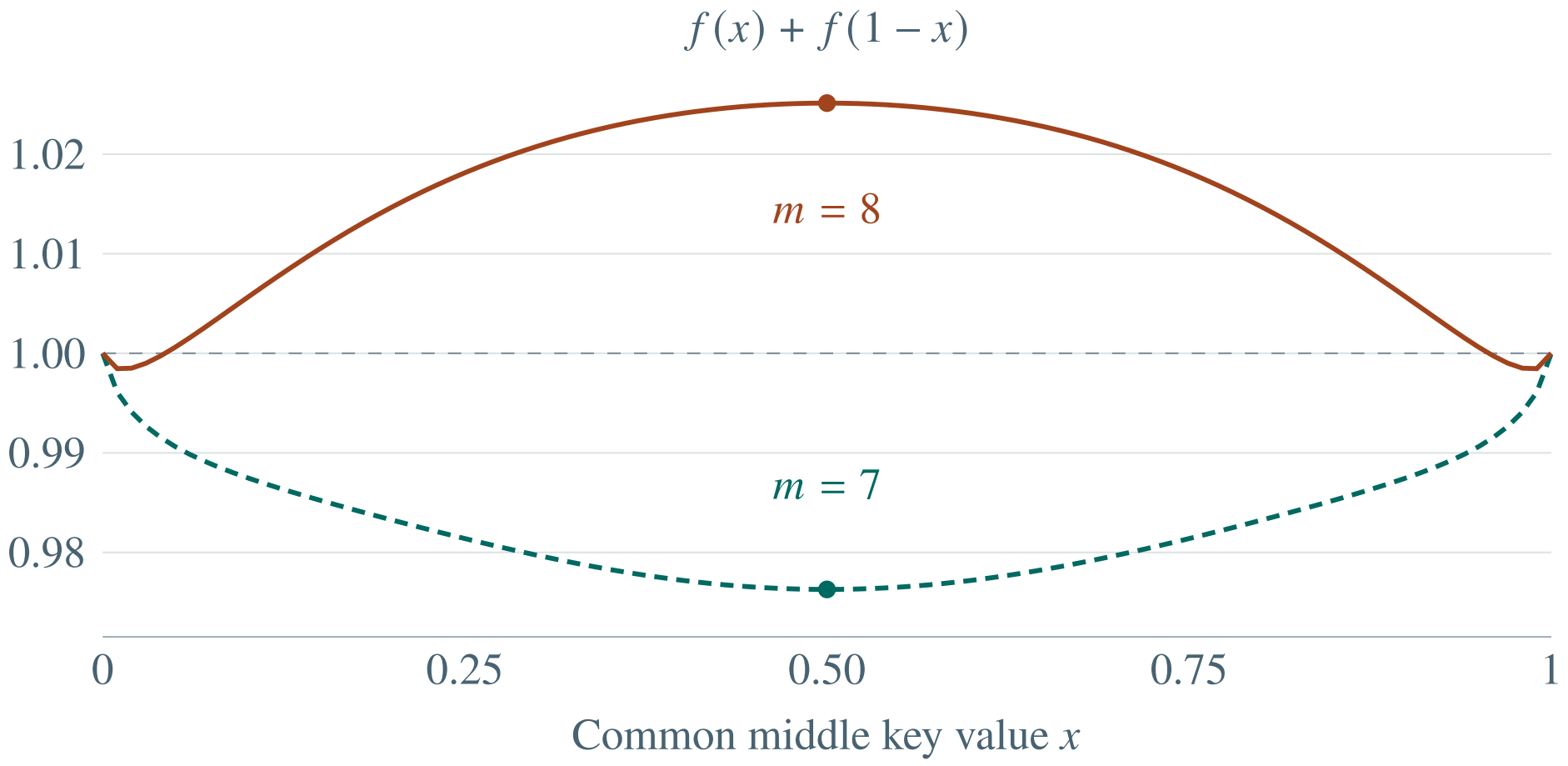
\captionof{figure}{The two-row objective in \eqref{eq:support} at equal weights.
For seven keys, Theorem~\ref{thm:seven} bounds the value by one. For eight keys,
placing all six middle keys at \(1/2\) gives \(14/(8+2\sqrt8)>1\).
The curves show numerical evaluations. The proof uses exact inequalities.}\label{fig:threshold}
\end{center}
\clearpage
\section{Tying queries to keys}\label{sec:tied}
Take a square matrix and require \(q=k\) in each head. Write
\(\mathcal G_n=\{A(q,q):q\in\mathbb R^n\}\) and
\(\mathcal T_n=\overline{\operatorname{conv}\mathcal G_n}\).
Different heads can have different orders, with a simultaneous permutation of row and column labels.
In this model the change occurs at four tokens.

For two tokens, the first diagonal entry is at least the first entry of the second row because
\(q_1(q_1-q_2)-q_2(q_1-q_2)=(q_1-q_2)^2\ge0\).
Both constant maps and the identity occur as limits with
\((2T,T),(T,2T),(-T,T)\), respectively. Their triangle is the entire hull.

For three tokens, write a matrix as a word listing its rows. Use the alphabet
\[
 A=(1,0,0),\quad F=(0,1,0),\quad E=(0,0,1),\quad
 B=\tfrac{A+F}{2},\quad C=\tfrac{A+F+E}{3},\quad D=\tfrac{F+E}{2}.
\]
\begin{proposition}\label{prop:three}
The 27 vertices of \(\mathcal T_3\) form five orbits under simultaneous permutations of the rows and columns. Representatives are \(EEE,AEE,BEE,DEE,ADE\).
\end{proposition}
\begin{proof}
Let \(V\) be the union of these five orbits. For the five representatives the table gives queries as \(T\to\infty\) and limits of the consecutive logit differences
\(q_i(q_2-q_1),q_i(q_3-q_2)\). Write \(+,-\) for \(+\infty,-\infty\). These limits give the indicated row probabilities by taking ratios.
\begin{center}
\begin{tabular}{@{}llccc@{}}
\toprule
Matrix & Queries & Row 1 & Row 2 & Row 3 \\
\midrule
\(EEE\)& \((T,2T,3T)\)& \((+,+)\)& \((+,+)\)& \((+,+)\)\\
\(AEE\)& \((-T,T,2T)\)& \((-,-)\)& \((+,+)\)& \((+,+)\)\\
\(BEE\)& \((-T^{-2},T,T^3)\)& \((0,-)\)& \((+,+)\)& \((+,+)\)\\
\(DEE\)& \((T^{-2},T^3,T^3+T)\)& \((+,0)\)& \((+,+)\)& \((+,+)\)\\
\(ADE\)& \((-T^3,T^{-2},T)\)& \((-,-)\)& \((+,0)\)& \((+,+)\)\\
\bottomrule
\end{tabular}
\end{center}
Thus \(\conv V\subseteq\mathcal T_3\). Conversely, by relabelling and simultaneous negation we may take \(q_1\le q_2\le q_3\) with \(q_2\ge0\). Write \(p(t)=\operatorname{softmax}(tq)\). For \(t\ge0\),
\[
 p(t)=3p_1 C + 2(p_2-p_1)D+(p_3-p_2)E,
 \qquad p_j=p_j(t).
\]
The coefficients are probabilities on \(C<D<E\). Dividing by the first or last exponential shows that \(p_1\) is nonincreasing and \(p_3\) is nondecreasing in \(t\). Hence \(p_3-p_2=p_3(1-e^{-t(q_3-q_2)})\) is nondecreasing too. Draw one \(U\) uniformly on \((0,1)\). In each row with \(t=q_i\ge0\), choose \(C\) if \(U\le3p_1\), \(E\) if \(U>1-(p_3-p_2)\), and \(D\) otherwise. Both thresholds are nonincreasing, so the letters are nondecreasing. If \(q_1<0\), its row is instead a mixture of \(A,B,C\) with weights \(p_1-p_2,2(p_2-p_3),3p_3\) evaluated at \(q_1\). Draw this letter independently. It never exceeds the other two in the order \(A<B<C<D<E\).

The head is the expected word. It remains to put the 22 nondecreasing words with last two letters in \(\{C,D,E\}\) in \(\conv V\). Of the ten without \(C\), five appear in the table and five satisfy
\[
\begin{aligned}
 2ADD&=AEE+AFF,& 2BDD&=AEE+FFF,& 2BDE&=AEE+FFE,\\
 2DDD&=DEE+DFF,& 2DDE&=EEE+FFE.
\end{aligned}
\]
In a word containing \(C\) but no \(B\), replace all occurrences of \(C\) simultaneously by \(A\) or by \(D\) with probabilities \(1/3,2/3\). This works since \(3C=A+2D\). Each result is one of the ten words above or \(AAA,AAD,AAE\in V\). The three remaining identities are
\[
 3BCC=AAA+BEE+FFF,\quad
 3BCD=AAD+BEE+FFF,\quad
 3BCE=AAE+BEE+FFE.
\]
Finally the five orbits have sizes \(3,6,6,6,6\). Deterministic matrices are extreme. For \(BEE,DEE,ADE\) the only other member of \(V\) supported within the indicated matrix is respectively \(AEE,EEE,AEE\), so none is a mixture of the others. \end{proof}

\subsection{An obstruction at four tokens}
For \(n\ge4\) use two affine coordinates
\[
 X(P)=(1-P_{11})+P_{21}+P_{31}+(1-P_{44}),\qquad
 Y(P)=P_{33}-P_{32}.
\]

The quantity \(X\) charges rows 1 and 4 for missing their own columns
and rows 2 and 3 for choosing column 1. We want to know how strongly
row 3 can still prefer itself to column 2 when \(X\) is small.
Since rows 3 and 4 share the score \(d=q_3q_4\), setting \(q_4=T\)
fixes the diagonal score of row 3 at \(d^2/T^2\). For fixed \(d>0\)
the error of row 4 in the limiting family below decays like
\((1+e^d)e^{-T^2}\). Eliminating \(T\) suggests a logarithm, provided
varying \(d\) or mixing heads at different scales cannot improve the tradeoff.

Set \(\pi(P)=(X(P),Y(P))\). Definability below is first-order over the
ordered real field with a predicate for membership in the specified set.
This allows suprema, limits and derivatives wherever they exist.

\begin{theorem}[An exact logarithmic boundary]\label{th:ob}
Let \(n\ge4\) and \(\pi(\mathcal G_n)\subseteq B\subseteq\pi(\mathcal T_n)\).
For all sufficiently small \(x>0\), put \(L=\log((1-x)/x)\).
Then
\[
 F_B(x)=\sup\{v:(u,v)\in B,\ u\le x\}
 =\max_{d>0}\frac{e^{d^2/y}-1}{1+e^{d^2/y}+e^d},
 \qquad y=L+\log(1+e^d).
\]
The maximizer is unique. The common boundary is strictly increasing and
strictly concave there. With \(A=\log(1/x)\) and \(h\) the positive
solution of \((h-2)e^h=4\), we have
\[
 F_B(x)=\frac{C}{A}+\frac{D}{A^2}+O(A^{-3}),\qquad
 C=\frac{h^2}{2+e^h},\qquad
 D=-C\log(1+e^{-h}).
\]
On \(\mathcal T_n\), \(X=0\) implies \(Y\le0\). Every such \(B\)
defines the full exponential function and hence is not semialgebraic.
\end{theorem}
The largest attainable advantage, understood as a supremum for \(X\le x\),
tends to zero more slowly than every positive power of \(x\).
One can see the obstruction directly. A semialgebraic graph would satisfy
a nonzero polynomial relation in \(x,F_B(x)\). Among its monomials, the
one with least power of \(x\), breaking ties by least power of \(F_B(x)\),
would dominate all others. The second term of the expansion lets us go
further and recover the logarithm itself by comparing \(x\) with \(sx\).
\begin{proof}
\textbf{Two sharp row bounds.}
For a single head with \(X\le x<1/n\) and \(Y>0\), rows 1 and 4 have
distinct strict diagonal winners, so after simultaneous negation if needed
\(q_1<0<q_4\) are the strict minimum and maximum.
Both \(q_2,q_3\) must be positive because a nonpositive query would
maximize its row at column 1, contradicting \(P_{21},P_{31}<1/n\).
Thus \(Y>0\) gives \(0<q_2<q_3<q_4\). Write \(T=q_4\) and \(d=q_3q_4\).
Since the weights in row 4 at columns 2 and 3 sum to at least \(1+e^d\)
before normalization,
\[
 x\ge 1-P_{44}\ge\frac{1+e^d}{1+e^d+e^{T^2}},
 \qquad T^2\ge y.
\]
In row 3, replacing the second weight by 1 and dropping all columns
outside \(\{2,3,4\}\) can only increase the positive difference \(Y\).
Consequently
\[
 Y\le \frac{e^{d^2/T^2}-1}{1+e^{d^2/T^2}+e^d}
 \le H(d,x):=\frac{e^{d^2/y}-1}{1+e^{d^2/y}+e^d}.
\]

Both bounds are sharp together. Fix \(d>0\) and \(T>\sqrt y\), so \(T^2>y>d\).
Send \(M\to\infty\) in the single heads with
\[
 q=(-M^2,M^{-1},d/T,T,-M^2/2,\ldots,-M^2/2).
\]
In the limit, rows 1 and \(5,\ldots,n\) choose column 1. Row 2 is
uniform on \(\{2,3,4\}\). Rows 3 and 4 are supported on these same
columns with respective weights \((1,e^{d^2/T^2},e^d)\) and
\((1,e^d,e^{T^2})\) before normalization. Thus the limiting coordinates are
\[
 X=\frac{1+e^d}{1+e^d+e^{T^2}}<x,\qquad
 Y=\frac{e^{d^2/T^2}-1}{1+e^{d^2/T^2}+e^d}.
\]
The strict inequality ensures feasibility at sufficiently large finite
\(M\). Taking \(T^2\downarrow y\) gives \(F_B(x)\ge H(d,x)\) for every \(B\).

\smallskip\noindent\textbf{Localizing the maximum.}
Write \(z=d^2/y\). For \(d\le L/2\) we have \(z\le d/2\), so
\(LH(d,x)\le Lz e^{z-d}\le d^2 e^{-d/2}\).
For \(d\ge L/2\), use \(y\ge L+d\) to get
\(d-z\ge dL/(L+d)\ge L/3\) and \(LH(d,x)\le Le^{-L/3}\).
At fixed \(d>0\), \(LH(d,x)\to c(d)=d^2/(2+e^d)>0\).
It follows that for large \(L\) the maximum is attained and all maximizers
lie in one compact subinterval of \((0,\infty)\).

Put \(t=1/L\) and \(\ell(d)=\log(1+e^d)\). Since
\(z=d^2t/(1+t\ell(d))\), the quotient \(H/t\) extends analytically
in \((d,t)\) across \(t=0\) on this interval. Its expansion is
\[
 H/t=c(d)+t\,c(d)\bigl(d^2/2-\ell(d)-c(d)\bigr)+O(t^2).
\]
Differentiation gives a unique maximum of \(c\) at \(h\), with
\(c''(h)<0\). Uniform convergence forces all maximizers to tend to \(h\).
The analytic implicit function theorem applied to \(\partial_d(H/t)=0\)
therefore gives a unique maximizing branch \(d(t)=h+O(t)\).
Since \(c'(h)=0\), the maximum \(E(x)=\max_d H(d,x)\) is an analytic
function of \(t\) at zero with expansion \(Ct+Dt^2+O(t^3)\).
Here \(h^2/2-C=h\) by the equation for \(h\).
Replacing \(L\) by \(A\) in the expansion preserves the stated error
because \(L-A=\log(1-x)=O(x)\).

\smallskip\noindent\textbf{Passing to the closed hull.}
From \(t'=t^2/(x(1-x))\) and
\(t''=t^2(2t-1+2x)/(x^2(1-x)^2)\), analyticity gives
\[
 E'(x)\sim Ct^2/x\longrightarrow\infty,\qquad
 E''(x)\sim-Ct^2/x^2.
\]
Extend \(E\) by \(E(0)=0\) and fix \(\delta>0\) so that \(E\) is strictly
increasing and strictly concave on \([0,\delta]\). The tangent at
\(x\in(0,\delta)\) bounds every single head with \(X\le\delta\) from
above. Since its height at \(\delta\) tends to infinity as \(x\downarrow0\)
and \(Y\le1\), for sufficiently small \(x\) it also bounds every head
with \(X\ge\delta\). The same affine bound holds throughout
\(\mathcal T_n\), so its positive slope gives \(Y\le E(x)\) whenever
\(X\le x\). Together with the lower bound this proves the formula for every \(B\).
Sending \(x\downarrow0\) proves the implication at \(X=0\).

\smallskip\noindent\textbf{Recovering the exponential.}
For each \(s>0\), replacing \(x\) by \(sx\) shifts \(A\) by \(-\log s\).
The second-order terms cancel to order \(O_s(A^{-3})\), giving
\[
 G(s):=\lim_{x\downarrow0}\frac{F_B(sx)-F_B(x)}{F_B(x)^2}
 =\frac{\log s}{C}.
\]
Hence \(G(s)/G'(1)=\log s\) is definable from \(B\) without additional
parameters. Reversing the graph defines the exponential. This is
impossible for a semialgebraic \(B\) by quantifier elimination over the
reals, since the exponential grows faster than every polynomial.
\end{proof}

In particular, no set \(S\) with
\(\mathcal G_n\subseteq S\subseteq\mathcal T_n\) is semialgebraic.
This includes averages of any fixed positive number of heads, all finite
mixtures and their closed hull. Conversely, the full exponential defines
\(\mathcal T_n\) and its projection by the softmax formula, Carath\'eodory's
theorem and closure.

\paragraph{Defining the exponential from the boundary.}
Logarithmic error bounds occur for an exposed face of the exponential
cone \cite[Theorem~4.13 and Remark~4.14(c)]{expcone}.
Here the two softmax rows give a common sharp bound that remains exact
after convex mixing. Once the logarithmic growth is known, an abstract
route to definability is also available. The closed convex hull of any
intermediate projection in Theorem~\ref{th:ob} is
\(K=\pi(\mathcal T_n)\). The ordered real field expanded by \(K\)
is a reduct of the real exponential field and so is o-minimal
\cite[Theorem~5.2]{wilkie}. Since \(1/F_K(1/t)\sim(\log t)/C\) as
\(t\to\infty\), Miller's growth dichotomy \cite{miller} implies that
this reduct defines the exponential. Our proof recovers the logarithm
by an explicit limit.

\clearpage
\begin{corollary}\label{cor:false}
Every closed semialgebraic set containing all tied scalar heads on
\(n\ge4\) tokens contains an initial segment of an explicit ray of false positives, excluding its endpoint.
The matrices on the segment differ only in row 3 and satisfy \(X=0,\ Y>0\).
\end{corollary}
\begin{proof}
In the limiting construction take \(d=h\). Let \(r,s\) be the
normalized rows with weights \((1,1,e^h)\), \((1,e^h,0)\) on columns
\(2,3,4\). Write \(P(t,v)\) for the matrix obtained by using
\((1-t)r+t e_3^\top\) in row 3 and \((1-v)e_4^\top+v s\) in row 4,
leaving the other limiting rows unchanged. Then \(Y=t\) and \(X=v\).
The displayed limits in the proof belong to this plane with
\(t\sim C/T^2\) and \(v\sim(1+e^h)e^{-T^2}\). By closedness they belong
to the outer set.

Intersect the preimage of the outer set with a closed square
\([0,\varepsilon]^2\). If the edge \(v=0\) contains no initial positive
interval of feasible \(t\), semialgebraicity on the line allows us to
shrink the square until \(v=0\) implies \(t=0\) there.
The semialgebraic \L{}ojasiewicz inequality \cite{basu} on this compact
intersection gives \(t^N\le K v\) for some \(N,K>0\), contradicting
the displayed asymptotics. Thus the outer set contains \(P(t,0)\) for
all sufficiently small \(t>0\). Theorem~\ref{th:ob} excludes this entire segment from
\(\mathcal T_n\), whereas \(P(0,0)\) itself belongs to \(\mathcal T_n\)
by taking \(T\to\infty\).
\end{proof}

This concerns exact tests with unbounded parameters and leaves room for
approximation or exact statements about particular linear specifications.

On four tokens, dropping any one of the four equalities in \(X=0\) allows
\(Y>0\). In order of the terms of \(X\), witnesses are given by the limits at
\(T\to\infty\) of single heads with query vectors
\[
 (0,-T,-2T,T),\quad (-T^2,-T,T^{-1},T),\quad
 (-T,T/2,-T^{-1},T),\quad (-T,1,2,4).
\]

\vspace{4mm}
\begin{center}
\begin{tikzpicture}[x=.30cm,y=.94cm,font=\small]
\foreach \v/\label in {0/0.34,1/0.36,2/0.38,3/0.40,4/0.42,5/0.44}{
 \draw[soft!22] (2,\v)--(40,\v);
 \node[left,text=soft] at (2,\v){\label};}
\foreach \v in {2,5,10,15,20,25,30,35,40}{
 \draw[soft] (\v,0)--(\v,-.08);
 \node[below,text=soft] at (\v,-.08){\v};}
\node[ink] at (21,-1.00){\(A=\log(1/X)\)};
\node[ink,anchor=base west,inner xsep=0pt] at (2,5.72){\(Y\log(1/X)\)};
\draw[densely dashed,rust,thick] (2,5.1183652)--(40,5.1183652);
\node[rust,anchor=base east,inner xsep=0pt] at (40,5.72){Limit \(C\simeq0.44237\)};
% h=2.37285636772941, C=0.44236730320759, y-axis scaled by 50 after subtracting 0.34
\draw[teal,line width=1.12pt] plot coordinates {
(2.0,0.4225592) (2.5,1.2280050)
(3.0,1.8631830) (3.5,2.3665756) (4.0,2.7683465) (4.5,3.0916400) (5.0,3.3540839)
(5.5,3.5690797) (6.0,3.7468271) (6.5,3.8951118) (7.0,4.0199044) (7.5,4.1258093)
(8.0,4.2164004) (8.5,4.2944717) (9.0,4.3622239) (9.5,4.4214041) (10.0,4.4734097)
(10.5,4.5193674) (11.0,4.5601924) (11.5,4.5966335) (12.0,4.6293081) (12.5,4.6587280)
(13.0,4.6853209) (13.5,4.7094459) (14.0,4.7314067) (14.5,4.7514611) (15.0,4.7698294)
(15.5,4.7867006) (16.0,4.8022378) (16.5,4.8165822) (17.0,4.8298565) (17.5,4.8421680)
(18.0,4.8536104) (18.5,4.8642666) (19.0,4.8742093) (19.5,4.8835030) (20.0,4.8922051)
(20.5,4.9003665) (21.0,4.9080329) (21.5,4.9152449) (22.0,4.9220392) (22.5,4.9284487)
(23.0,4.9345031) (23.5,4.9402292) (24.0,4.9456513) (24.5,4.9507916) (25.0,4.9556699)
(25.5,4.9603047) (26.0,4.9647126) (26.5,4.9689088) (27.0,4.9729073) (27.5,4.9767209)
(28.0,4.9803613) (28.5,4.9838395) (29.0,4.9871653) (29.5,4.9903480) (30.0,4.9933961)
(30.5,4.9963174) (31.0,4.9991193) (31.5,5.0018085) (32.0,5.0043912) (32.5,5.0068734)
(33.0,5.0092604) (33.5,5.0115573) (34.0,5.0137689) (34.5,5.0158996) (35.0,5.0179534)
(35.5,5.0199342) (36.0,5.0218457) (36.5,5.0236912) (37.0,5.0254739) (37.5,5.0271968)
(38.0,5.0288627) (38.5,5.0304742) (39.0,5.0320338) (39.5,5.0335439) (40.0,5.0350066)
};
\node[teal] at (29,4.50){Limiting heads of Theorem~\ref{th:ob}};
\end{tikzpicture}

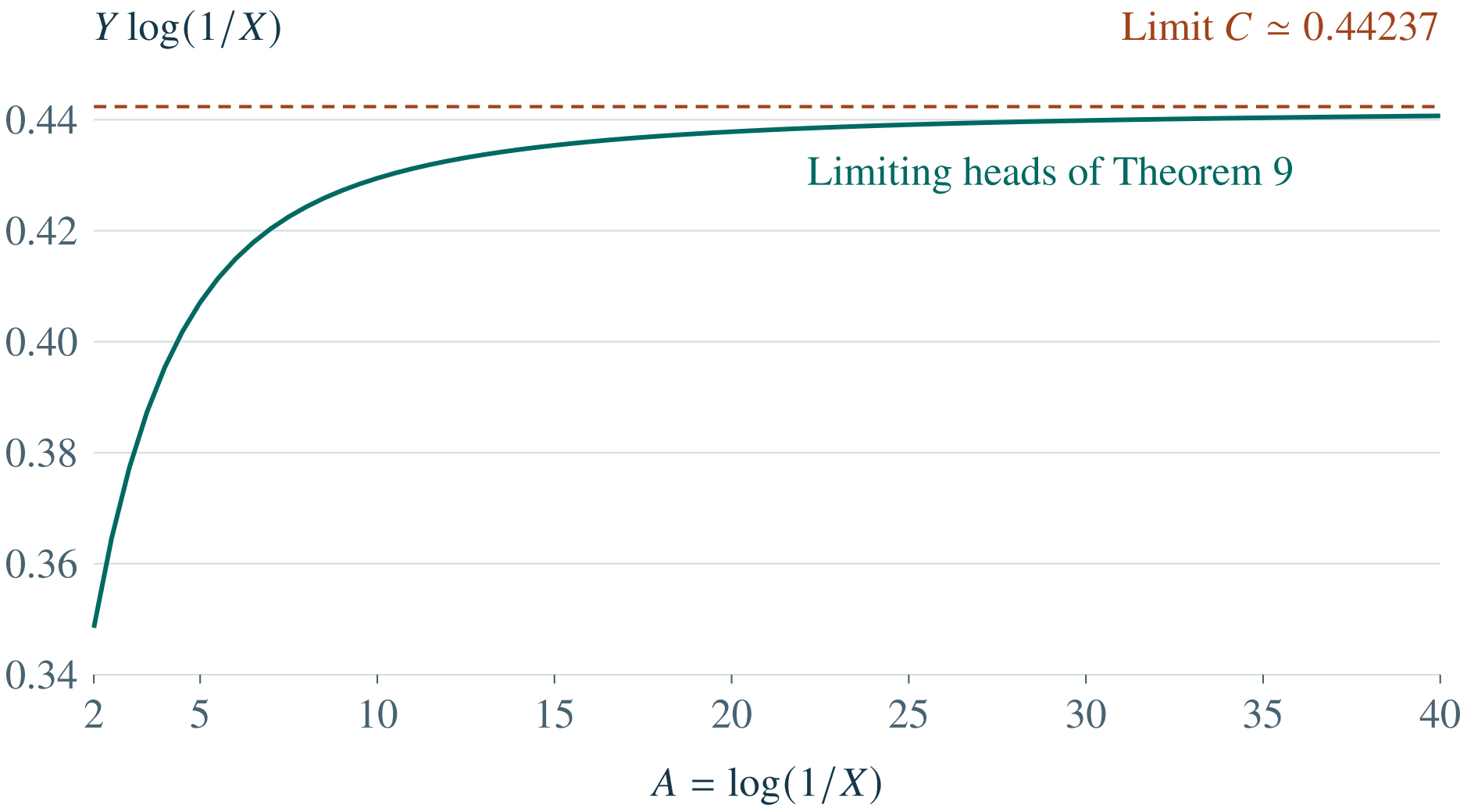
\captionof{figure}{Logarithmic decay for an explicit family of limits of single heads.
The curve evaluates the two displayed coordinates in Theorem~\ref{th:ob}
at \(d=h\), with \(T^2=\log((1+e^h)(e^A-1))\).
This fixes the maximizer of the leading coefficient. The exact boundary
optimizes \(d\) separately at each sufficiently small \(X\).}
\end{center}
\paragraph{Loss of reversibility under mixing.}
Although symmetry of the unnormalized weights makes each tied head
reversible, averaging transition matrices differs from mixing stationary
edge measures \cite[Sec.~9]{wolfer}. For example, the equal mixture for
\(\sqrt{\log 2}(0,1,2)\) and the zero vector has products \(38/1323\)
and \(55/2646\) around the two orientations of the three-cycle.

\clearpage
\section{A four-token obstruction invisible on triples}\label{sec:example}

The three-token hull has just 27 vertices, so it is tempting to check
a larger table three tokens at a time. We give a positive rational
table \(P\) for which every principal triple, renormalized by rows, lies
strictly inside the set of finite tied scalar mixtures. Yet a single
linear inequality separates \(P\) from the closed four-token hull
\(\mathcal T_4\). The obstruction comes from tying the queries to the
keys, since independent scalar heads can realize \(P\) even with a common
key order.

\paragraph{Changing one score.}
Write \(s\) for row softmax and \(A(u,u)=s(uu^\top)\). Starting with
\(u=cv\), where \(v=(-3,1,2,3)^\top\) and \(c=\sqrt{\log 2}\), raise
only the last diagonal score by \(7\log 2\). This multiplies the last
unnormalized weight by 128 while leaving row 3 and the score it shares
with row 4 untouched. Thus \(G=c^2(vv^\top+7e_4e_4^\top)\) and
\(P=s(G)\). Scaling each row of exponential weights by a power of two
gives the integer matrix \(N\) below, with \(P_{ij}=N_{ij}/\sum_k N_{ik}\).
\[
N=\begin{pmatrix}
262144 & 64 & 8 & 1\\
1 & 16 & 32 & 64\\
1 & 256 & 1024 & 4096\\
1 & 4096 & 32768 & 33554432
\end{pmatrix}.
\]
\paragraph{Two convex tests that miss the obstruction.}
We can check the full matrix of second moments and check scores
and probabilities jointly within each row. The same pair \(G,P\)
passes both tests and even satisfies \(P=s(G)\). With \(B=[-4,4]^4\) and \(q=0\),
\begin{align*}
(q,G)&\in\operatorname{conv}\{(u,uu^\top)\mid u\in B\},\\
(q,G_{i,:},P_{i,:})&\in\operatorname{conv}
 \{(u,u_i u^\top,s(u_i u^\top))\mid u\in B\}
 \qquad (1\le i\le4).
\end{align*}
For the first test use \(c(-3,1,2,\pm4)^\top\) with probabilities
\(7/8,1/8\). For the second, \(cv\) reproduces rows 1 through 3 and
\(c(-9/4,3/4,3/2,4)^\top\) reproduces row 4. Splitting each mass equally
between a vector and its negative gives mean zero without changing any
score. These witnesses agree on the displayed variables, but a tied
mixture needs one distribution on \(u\) for all four probability rows.

\paragraph{Independent queries with a common key order.}
Each row is monotone in the displayed order and strictly positive,
so \(M(p)=1-4\min_j p_j<1\). The maxima of \(L_2,L_3\) occur in row 1
and equal \(133/262217,21/262217\), while those of \(R_2,R_3\) occur
in row 2 and equal \(45/113,77/113\). Both inequalities
in \eqref{eq:test} are therefore strict. By Theorem~\ref{thm:seven},
\(P\) is interior to \(\mathcal O_{4,4}\) and hence to \(\mathcal P_{4,4}\)
in the row-sum affine space. Applying the simplex argument at the end of
the proof of Theorem~\ref{thm:scalar-trace} inside \(\mathcal O_{4,4}\)
gives an exact mixture of finite heads with this same order.

\paragraph{The four triples.}
For each triple \(I\) in increasing order, the target is
\((N_{ij}/\sum_{k\in I}N_{ik})_{i,j\in I}\).
Number the 27 vertices of Proposition~\ref{prop:three} from zero in
lexicographic order of their row-major entries. The seven vertices
listed for each triple span a six-dimensional simplex, so a strictly
positive least barycentric coordinate certifies interior membership.
\[
\begin{array}{ccr}
I & \text{indices} & \text{least weight}\\ \hline
123 & 0,7,14,16,17,18,24 & 1/32777\\
124 & 6,10,14,15,23,24,26 & 1/33558529\\
134 & 6,10,14,15,17,24,26 & 1/33587201\\
234 & 0,3,4,6,8,15,17 & 2/8201
\end{array}
\]
\texttt{rational\_example.py} verifies the four simplices by exact elimination.
Because the weights are strictly positive, we can move each vertex to a nearby
finite head and solve again for positive weights by continuity.

\paragraph{A four-token test.}
The coordinates of Theorem~\ref{th:ob} suggest comparing row 3's preference
for itself over column 2 with the cost of keeping rows 1 and 4 concentrated.
For a four-token table \(R\) we double three of the four penalties in
\(X\), obtaining
\[
D(R)=2(1-R_{11})+2R_{21}+R_{31}+2(1-R_{44}).
\]
Every \(R\in\mathcal T_4\) satisfies
\[
 R_{33}-R_{32}-D(R)\le 74/1000 .
\]
The violation at \(P\) is \(6787556716097167373/140838859811366785500>0.04819\).

Since the left side is affine and continuous, it suffices to check
\(R=A(u,u)\). If \(R_{11}\le 1/2\) or \(R_{44}\le 1/2\), then \(D(R)\ge1\).
Otherwise the two strict winners must be opposite extremes, so after
simultaneous negation if needed, \(u_1<0<u_4\) are the minimum and maximum.
For \(u_3\le0\) we have \(R_{33}\le R_{31}\), while \(u_3>0\) and \(u_2\le0\)
give \(R_{33}\le1/2\) and \(R_{21}\ge1/4\). A positive difference therefore
requires \(0<u_2<u_3=a<u_4=b\).

Let $h=a(b-a)$, $L=b(b-a)$, so $0<h<L$ and $a^2=h^2/(L-h)$.
The ratios $R_{32}/R_{33}\ge e^{-a^2}$, $R_{34}/R_{33}=e^h$
and $R_{43}/R_{44}=e^{-L}$ give the upper bound
\[
 R_{33}-R_{32}-D(R)
 \le g(h,L)-\frac{2}{1+e^L},
 \qquad g(h,L)=\frac{1-e^{-h^2/(L-h)}}{1+e^h+e^{-h^2/(L-h)}}.
\]
For $h\ge4$ we have $g\le1/(1+e^4)<1/49$. For $0<h\le4$ and $L\ge32$
we have $g\le h^2e^{-h}/28\le4e^{-2}/28<1/49$.
On a remaining rectangle $[h_0,h_1]\times[L_0,L_1]$ take $z=0$ if $L_0\le h_1$
and $z=e^{-h_1^2/(L_0-h_1)}$ otherwise. An upper bound is
\[
 \frac{1-z}{1+e^{h_0}+z} -\frac{2e^{-L_1}}{1+e^{-L_1}} .
\]
Starting at \([0,4]\times[0,32]\), discard boxes with \(h_0\ge L_1\)
or upper bound at most \(74/1000\) and bisect the rest along a longest
side, choosing \(L\) on ties. The script visits 7,755 boxes. It bounds
each exponential \(e^x\) from below by starting at
\(\max(0,1+x/2^{28})\) and squaring 28 times, rounding down to multiples
of \(2^{-96}\) initially and after each step. Since \(1+t\le e^t\), these
substitutions can only increase the upper bound.

The same violation can be detected directly in the output \(O=RV\).
Taking \(V=[e_1,e_3-e_2,e_4]\) retains exactly the columns and contrast
needed to write the inequality as
\[
 2O_{11}-2O_{21}-O_{31}+O_{32}+2O_{43}\le 4.074 .
\]

\paragraph{Conditioning a mixture on a subset.}
The triple tests can also reject a genuine mixture. Conditioning multiplies
each component's weight by the mass it retains before renormalization,
so different rows can end up with different mixture weights.
Average the two finite tied heads with
\(u=\sqrt{\log 2}\,(1,3,0,4)^\top\) and with its first two coordinates
interchanged. The first head's first two rows have unnormalized weights
\((2,8,1,16)\) and \((8,512,1,4096)\), with totals \(27\) and \(171\cdot27\).
After mixing, restrict to tokens \(1,2,3\) and normalize each row.
The resulting matrix satisfies
\[
 P_{12}=P_{21}=\frac{8(171+1)}{11\cdot171+521}=\frac{688}{1201}>\tfrac12 .
\]
Yet every vertex in Proposition~\ref{prop:three} has \(P_{12}+P_{21}\le1\).
Thus separate triple feasibility is neither necessary nor sufficient.

In fact, on any proper subset of size \(l\ge2\) the conditional sum can
approach two. Put \(1,K\) on its first two tokens, \(M\) on one outside
token and zero elsewhere, scale by \(\sqrt{\log 2}\), and average with
the head swapping the first two tokens. For fixed \(K>1\), as \(M\to\infty\)
the head with smaller query dominates the retained mass in each of those
rows because the original denominators grow as \(2^M\) and \(2^{KM}\).
Both cross probabilities tend to \(2^K/(2^K+l)\), hence to one as
\(K\to\infty\). For a tied head of any width on the subset itself, each
cross probability is bounded by its two-token counterpart. Those two sum
to at most one since \(2G_{12}\le G_{11}+G_{22}\) for every Gram matrix
\(G\), and mixing preserves this linear restriction.
\section{The cost of using several keys per value}\label{sec:split}

The output test above relies on being able to distinguish particular
columns. When several positions carry the same value, only their total
weight affects the output. We return to independent scalar queries and
keys and give each of \(m\) symbols \(R\) positions with a common value
\(v_j\) and freely chosen keys \(k_{jr}\). For a table \(A\) on the \(mR\)
positions, define aggregation and its uniform right inverse by
\[
 (\pi_R A)_{ij}=\sum_{r=1}^R A_{i,jr},\qquad
 (P^{[R]})_{i,jr}=P_{ij}/R .
\]
If the keys within each symbol are identical, the factor \(R\) cancels
in softmax. Otherwise the effective score of symbol \(j\) is
\(\log(R^{-1}\sum_r e^{qk_{jr}})\), which need no longer be linear in \(q\).

\paragraph{A six-position example.}
Take three symbols with key pairs \((-20,0),(-19,-19),(20,0)\) and queries
\(-\log100,-\log(5/4),\log100\). The large queries favor opposite
extremes, while at the moderate negative query the two copies of
\(-19\) together outweigh the symbol containing \(-20\).
The diagonal probabilities exceed \(0.98,0.60,0.99\), respectively.
On three unsplit symbols even a mixture has trace at most \(5/2\), since
in each head the middle key has probability at most \(1/2\) in every row.
With the three standard basis vectors as values, the outputs themselves
exhibit this separation.

\paragraph{Counting copies per symbol.}
For one head we require only \(\pi_R A(q,k)=P\). For mixtures we can
also require the entire split table \(P^{[R]}\), because averaging over
the \(R\) simultaneous cyclic shifts of the copies of all symbols spreads
each mass uniformly. This works for finite heads and in the closure, so
\[
 \mathcal C_R=\{P:P^{[R]}\in\mathcal P_{n,mR}\}
             =\pi_R\mathcal P_{n,mR}.
\]
Every vertex uses only proper supports by Proposition~\ref{prop:scalar-vertices},
so leaving new positions unused gives \(\mathcal C_R\subseteq\mathcal C_{R+1}\).

The cost of extra positions is easiest to see for rows that request
different symbols almost exclusively. Along either chain, each row
inherits positions that were useful to the preceding row but are now
errors. Diluting them to order \(\delta\) costs a factor of order
\(1/\delta\) at each step, which explains the exponent below.

\begin{theorem}[The cost of splitting columns]\label{thm:split}
Fix \(n\ge1,m\ge2\). Let \(s=\min(n,m)\) and \(d=\lceil s/2\rceil\).
As \(\delta\downarrow0\), the least \(R\) sufficient for every
row-stochastic \(P\) with \(P_{ij}\ge\delta\) satisfies
\[
 R=\Theta_{n,m}\bigl(\delta^{-(d-1)}\bigr)
\]
both for \(\mathcal C_R\) and for exact mixtures of finite heads.
For \emph{one finite head after aggregation}, every such table can be
realized with \(R=O_{n,m}(\delta^{-(\lceil n/2\rceil-1)})\).
Hence for \(n\le m\) the two costs agree in order.
\end{theorem}

\begin{proof}
\textbf{Necessity even with mixtures.}
Take \(s\) rows concentrated on distinct symbols with mass \(\delta\)
on each other symbol, repeating the first row as needed. By averaging,
some dictionary component on \(mR\) positions has total mass outside
the requested symbols on these \(s\) rows at most \(\eta=s(m-1)\delta\).
For \(\eta<1/2\) their supports must be distinct and proper, so one
chain contains \(a\ge d\) of them. Its strictly increasing support
sizes \(u_1,\ldots,u_a\) satisfy
\[
 u_1\ge1,\qquad \eta u_l\ge(1-\eta)u_{l-1}\quad(2\le l\le a),
 \qquad R\ge(1-\eta)u_a .
\]
The middle inequality counts the preceding row's correct positions
among the next row's errors. Iterating it gives the lower bound.

\smallskip\noindent\textbf{Sufficiency with finite mixtures.}
Take an integer \(b>1/\delta\) of order \(1/\delta\) and \(R=b^{d-1}\).
For a linear functional with coefficient rows \(c_i\), select a
maximizing symbol in each row. Arrange the distinct selected symbols
in two lists of length at most \(d\). For level \(l\) of a list take
\(b^{l-1}\) copies of its symbol. A row selecting this level uses the
uniform distribution on all positions taken so far in that list.
The lists are disjoint. Empty lists are allowed, and if only one
symbol is selected a single position suffices.

The resulting projected dictionary matrix loses at most
\(b^{-1}\sum_i\operatorname{osc}(c_i)\) from the unrestricted maximum,
where \(\operatorname{osc}\) is the range. Any \(P\) in the theorem
loses at least \(\delta\sum_i\operatorname{osc}(c_i)\).
Thus \(P\) is in the relative interior of \(\mathcal C_R\) by strict
separation in every nonconstant direction. Write \(P=(1-t)Q+tU\)
with \(Q\in\mathcal C_R\), \(U\) the uniform table and \(t>0\) small.
Then \(P^{[R]}\) is interior in the full hull on \(mR\) positions.
Theorem~\ref{thm:scalar-trace} gives the exact finite mixture.

\smallskip\noindent\textbf{A single finite head.}
To fit all rows with one head we give each row its own group of
positions and tune their weights to offset the inherited mass.
Split the rows as evenly as possible into lists with signs
\(\sigma=-1,+1\). At level \(l\) of either list allocate to row \(i\)
a group \(I_i\) of \(h_l=b^{l-1}\) positions \emph{per symbol}, with
\(b=\lceil 2/\delta\rceil+1\) and \(R\) the total over both lists.
The groups partition \([R]\). For a variable positive probability
vector \(w_i\) and \(r\in I_i\), set
\[
 q_i=\sigma T^{-2l},\qquad
 k_{jr}=\sigma\big(T^{2n+2}-T^{2l-1}+T^{2l}\log w_{ij}\big).
\]
Write \(F_T(w)\) for the aggregated table. Uniformly on compact
subsets of the positive row simplices it converges to
\[
 F_\infty(w)_{ij}=\frac{H_l+h_l w_{ij}}{mH_l+h_l},
 \qquad H_l=\sum_{a<l}h_a .
\]
After subtracting the common leading logit, previous positions on
the same side have limiting weight one, current ones have weight
\(w_{ij}\), and all others have weight zero. The inverse affine map
at \(P\) gives
\[
 w^*_{ij}=(1+mH_l/h_l)P_{ij}-H_l/h_l\ge\delta/2.
\]
This margin lets us pass from a limiting fit to an exact one.
On a small closed ball about \(w^*\) in the row-sum affine space,
\(w\mapsto F_\infty^{-1}(P-F_T(w)+F_\infty(w))\)
converges uniformly to \(w^*\), so for large finite \(T\) this continuous
map takes the ball into itself. At a Brouwer fixed point \(F_T(w)=P\).
\end{proof}

\subsection{Zero entries and nested supports}
Every positive table now has some finite cost, but an exact zero forces
every component of positive weight to avoid that symbol in the given row.
Aggregation preserves nested supports, although disjoint sets of positions
can represent the same symbols. Let \(\mathcal L\) consist of stochastic
tables whose rows split into two lists with nested supports within each
list, allowing equality. The lists may share symbols. In the example
below each row has one private symbol and one shared symbol available.
\begin{theorem}[The union over all finite multiplicities]\label{thm:zeros}
We have \(\bigcup_{R\ge1}\mathcal C_R=\conv\mathcal L\).
For \(n\ge3\), consider symbols \(0,1,\ldots,n\) and rows
\(P_i=(1-x_i)e_0^\top+x_i e_i^\top\), \(0\le x_i\le1\).
Then for every \(R\ge1\),
\[
 P\in\mathcal C_R\quad\Longleftrightarrow\quad
 \sum_i x_i\le 2-\frac1{R+1}.
\]
Thus for these dimensions the union is dense in all stochastic
tables but is not closed.
\end{theorem}
\begin{proof}
Projecting a dictionary matrix preserves inclusions and gives a table
in \(\mathcal L\). Conversely, each row of a table in \(\mathcal L\) lies
in the relative interior of its support simplex, so we can enclose it
in a simplex with rational vertices in that interior. Taking products
of the row mixtures gives a finite mixture of rational tables with
exactly the original supports.

For a rational table, follow each list from small to large supports.
By inclusion we can multiply each row by a positive integer so that
its entries are integral and dominate the previous counts coordinatewise.
Choose nested sets of copies with these counts, allocating disjoint copies
to different lists. For sufficiently large \(R\) the supports are proper
and give a dictionary matrix projecting to the required table, so a single
\(R\) works for any finite mixture.

For the displayed family every positive-weight component must respect
all zeros. Within a chain at most one row can use a private symbol,
since later rows inherit its positions. If two rows use private
symbols, a third row uses only symbol zero and precedes one of them.
That private row must then spend at least \(1/(R+1)\) on symbol zero.
This proves necessity. The vertices of the indicated slice of the
unit cube are \(0,e_i,e_i+\frac{R}{R+1}e_j\) for \(i\ne j\),
since at most one coordinate can be fractional. The last vertex uses
one position of symbol \(i\) on one side. On the other side take
one position of symbol zero for the remaining rows and add all \(R\)
positions of \(j\) for row \(j\). The first two types are immediate.
Hence the union on this slice has \(\sum_i x_i<2\), while density
follows from Theorem~\ref{thm:split}.
\end{proof}
\subsection{One head with many queries}

The construction in Theorem~\ref{thm:split} pays for a new group of
positions at every row, even if two consecutive rows are nearly
identical. With many rows and few symbols we can save copies by visiting
similar distributions in succession. Let \(R_1(P)\) be the least number
of copies per symbol for exact realization by one finite head after
aggregation, with all queries and keys free.

\begin{theorem}\label{thm:paths}
For \(n,m\ge3\) and \(0<\delta\le1/(4m^2)\), with absolute
implicit constants,
\[
 \max_{P_{ij}\ge\delta}\log R_1(P)
 =\Theta\!\left(n^{(m-2)/(m-1)}\log(1/\delta)\right).
\]
In particular, with three output symbols the logarithm grows as
\(\sqrt n\log(1/\delta)\).
\end{theorem}

\begin{proof}
Put \(d=m-1\), \(L=\log(1/\delta)\) and
\[
 D(i,k)=\log\max_j (P_{ij}/P_{kj})\ge0 .
\]
Thus \(e^{D(i,k)}\) is the least factor by which row \(k\) must grow to
dominate row \(i\) coordinatewise. This directed distance is the Funk
metric in the convention of Lemmens and Walsh \cite{funk}.
The exponent \(1-1/d\) also occurs in worst-case Euclidean tours
\cite[Sec.~1]{tour}. Here we bound the cost of a path through the rows
by packing and grid arguments with constants independent of dimension.

\smallskip\noindent\textbf{A necessary path on each side.}
In a realizing head, take rows of one nonzero query sign and
order them by decreasing absolute query. For that side let
\(b_{jr}\ge0\) be the distance of the key from its preferred
extreme, the maximum for positive queries and the minimum for
negative ones. Put \(Z_i=\sum_{j,r} e^{-|q_i|b_{jr}}\ge1\).
All terms are nondecreasing along the list. Thus for consecutive rows
\(i,k\) we have \(Z_k P_{kj}\ge Z_i P_{ij}\) for every \(j\), so that
\(\log Z_k-\log Z_i\ge D(i,k)\). If the last row has an entry
at least \(1/2\), then \(Z_{\rm last}\le2R\), since the corresponding
symbol has only \(R\) terms bounded by one. Hence the total cost
of this list is at most \(\log(2R)\).

\smallskip\noindent\textbf{Forcing a long path.}
Choose \(n\) points of \([L/2,L]^d\) at pairwise \(\ell_1\)
distance at least \(\rho=dL n^{-1/d}/(8e)\). Indeed, an
\(\ell_1\) ball of radius \(\rho\) has volume
\((2\rho)^d/d!\le (L/4)^d/n\), so a greedy choice succeeds.
Use each point as the last \(d\) coordinates of
\(z_i=(-\log P_{ij})_j\), completing the probability row in the
first column. This column has mass at least \(1-d\sqrt\delta>1/2\),
so every query is nonzero. One sign has at least \(n/2\) rows.
For any consecutive pair on its list,
\[
 2mD(i,k)\ge \|z_k-z_i\|_1+
 \sum_j(z_{kj}-z_{ij}).
\]
This follows by summing the positive parts of the coordinate
differences. The last sum telescopes, losing at most \(mL\).
Consequently
\[
 \log(2R)\ge \frac{(n/2-1)\rho}{2m}-L/2.
\]
Since \(d/m\ge2/3\) and \(n^{1-1/d}\ge\sqrt n\), this proves
the asserted lower bound for all sufficiently large \(n\) with an
absolute threshold. For bounded \(n\), use three rows each concentrating
on a different symbol with all other entries \(\delta\).
Two have the same sign and their cost is at least
\(\log(1/(2\delta))\), so \(R\ge1/(4\delta)\).
Any further rows may repeat the first.

\smallskip\noindent\textbf{Finding a short path.}
For \(p_i=\max_j P_{ij}\), put \(v_{ij}=\log(p_i/P_{ij})\).
The points \(v_i\) belong to the union of the \(m\) coordinate
faces of \([0,L]^m\) where a coordinate vanishes. Assign each point
to one such face. We have
\[
 D(i,k)\le\log p_i-\log p_k+\|v_k-v_i\|_\infty .
\]
The logarithmic terms telescope to at most \(\log m\).
On a face with \(N\ge1\) points, subdivide every free coordinate
into \(b=\lfloor N^{1/d}\rfloor\) equal intervals. Visit the
\(b^d\le N\) cell centers in a path with adjacent cells consecutive
by traversing consecutive slices in alternating directions, recursively
in the dimension. From each center visit its assigned points and
return, at total extra cost at most \(NL/b\) in \(\ell_\infty\).
Shortcutting the centers gives a path of length at most
\(2NL/b\le4LN^{1-1/d}\).
The sum of \(N^{1-1/d}\) over occupied faces is at most
\(m^{1/d}n^{1-1/d}\le2n^{1-1/d}\) by concavity. Joining the
paths costs at most \(L\) per occupied face. Thus the rows can
be ordered with total directed cost \(S=O(Ln^{1-1/d})\).

\smallskip\noindent\textbf{Realizing a prescribed path.}
Renumber the rows in this order and now set
\[
 Z_i=2i\delta^{-1}\exp\left(\sum_{a<i}D(a,a+1)\right),
 \qquad t_{ij}=Z_iP_{ij},\qquad H_{ij}=\lfloor t_{ij}\rfloor+1 .
\]
Put \(H_{0j}=0\). We have \(t_{1j}\ge2\) and
\(t_{ij}\ge i t_{i-1,j}/(i-1)\ge t_{i-1,j}+2\) for \(i>1\).
Thus
\[
 h_{ij}=H_{ij}-H_{i-1,j}>0,
 \qquad
 w^*_{ij}=\frac{t_{ij}-H_{i-1,j}}{h_{ij}}\in(0,1).
\]
Take \(R=\max_j H_{nj}\le2n\delta^{-1}e^S+1\).
At level \(i\) use \(h_{ij}\) copies of symbol \(j\), all with
key \(T^{2n+2}-T^{2i-1}+T^{2i}\log w_{ij}\). Unused keys are
zero. Give row \(i\) query \(T^{-2i}\).

Subtract \(T^{2n+2-2i}\) from every logit in row \(i\), and let
\(G_T(w)_{ij}\) denote the sum of the resulting exponential weights
on symbol \(j\), before normalization. Uniformly on a small closed
ball about \(w^*\) contained in \((0,1)^{n\times m}\),
\[
 G_T(w)_{ij}\longrightarrow H_{i-1,j}+h_{ij}w_{ij}.
\]
Earlier levels have limiting weight one, later and unused positions
have limiting weight zero. The map with entries
\(w_{ij}+(t_{ij}-G_T(w)_{ij})/h_{ij}\) therefore converges
uniformly to \(w^*\) and maps that ball into itself for large
finite \(T\). A Brouwer fixed point yields \(G_T=t\) and hence
the requested normalized table. Finally
\(\log R\le S+L+\log(3n)=O(Ln^{1-1/d})\).
\end{proof}

\paragraph{A sharp exponent for a larger range of dimensions.}
When \(n\le\binom{m}{\lfloor m/2\rfloor}\), the single-head upper
bound in Theorem~\ref{thm:split} is sharp for fixed \(n,m\) as
\(\delta\downarrow0\). Choose distinct sets \(S_i\) of size
\(\lfloor m/2\rfloor\), put mass \(\delta\) on each symbol outside
\(S_i\), and distribute the remaining mass equally inside.
Each ordered pair of different rows has cost at least
\(\log(1/(m\delta))\), by testing a symbol of \(S_i\setminus S_k\).
At least \(\lceil n/2\rceil\) rows belong to one query sign.
The necessary path estimate with \(Z_{\rm last}\le mR\) now gives
\(R\ge m^{-1}(m\delta)^{1-\lceil n/2\rceil}\).
For example, with five rows and four symbols the worst order for a
single aggregated head is \(\delta^{-2}\), whereas the worst
multiplicity for finite mixtures has order \(\delta^{-1}\).
\subsection{Prescribed queries}
Fixing the queries in advance removes the freedom to arrange nearby
rows together or choose their spacing. Repeated queries force equal rows
and a zero query forces the uniform row. After these checks, delete
duplicates and zero queries and let \(R_q(P)\) be the least multiplicity
for one head realizing \(P\) exactly after aggregation, taking one if no
queries remain.

For \(q_i=i\), the unnormalized weights of each symbol are power sums
of the same positive numbers \(e^{k_{jr}}\). Thus equal-weight quadrature
already gives existence for every positive \(P\). Set \(P_{0j}=1\).
For large \(t\), the matrix \(D_{il}=t^{-(i-l)^2}\), \(0\le i,l\le n\),
approaches the identity, so \(b=D^{-1}P\) is positive. The measure with
masses \(b_{lj}t^{-l^2}\) at \(t^{2l}\) has moments \(t^{i^2}P_{ij}\)
through degree \(n\), including mass one. Its \(n+1\) atoms are interior
to \([1/2,2t^{2n}]\), so it is nonsingular through degree \(n\).
Peled \cite[Remark~2.1]{peled} gives an equal-weight quadrature with
positive nodes for every sufficiently large common size. Taking their
logarithms as keys realizes \(P\), since the factor \(t^{i^2}\) cancels
in each row.

To quantify the cost for arbitrary queries, we compare the growth
between successive powers. A small gap can amplify even a modest change
in a probability ratio, as the exponents in \(B_i\) below illustrate.

For each sign list the absolute query values in increasing order
\(0<a_1<\cdots<a_s\), indexing the corresponding rows in this order.
Set \(a_0=0\), \(P_{0j}=1\), \(h_i=a_i-a_{i-1}\). For a positive
table define on this list
\[
 B_i=\max_j
 \left(\frac{P_{ij}}{P_{i+1,j}}\right)^{1/h_{i+1}}
 \left(\frac{P_{ij}}{P_{i-1,j}}\right)^{1/h_i},\quad 1\le i<s,
 \qquad \beta_s=\sum_{i=2}^s\frac{a_i+a_{i-1}}{h_i}.
\]
Let \(\beta\) be the larger of the two sums, with empty sums zero.
Define \(L_q(P)\) as the maximum of one and the following quantities
obtained by varying the sign, level \(1\le l\le s\) and symbol \(j\).
\[
 \frac{P_{lj}^{a_{l-1}/h_l}}{P_{l-1,j}^{a_l/h_l}}\prod_{i<l} B_i^{a_i}.
\]

\begin{theorem}[Prescribed queries]\label{thm:moments}
For positive compatible tables there is a constant \(C_q\) depending only on the queries such that
\(R_q(P)\ge L_q(P)\) and every integer \(R\ge C_q L_q(P)\) works.
For \(0<\delta\le 1/m\) put \(K=(1-(m-1)\delta)/\delta\).
Uniformly in \(m\ge2\), over the compatible stochastic tables,
\[
 K^\beta \ \le\ \max_{P_{ij}\ge\delta} R_q(P)
 \ \le\ \lceil C_q K^\beta\rceil .
\]
In particular, \(q_i=i\) gives \(\beta=n^2-1\).
\end{theorem}

For four rows the worst-case exponent falls from fifteen for
\((1,2,3,4)\) to three for \((-2,-1,1,2)\) and to one for free queries
with \(m\ge4\) fixed (Theorem~\ref{thm:split}). These are rates as
\(\delta\downarrow0\), with constants that may deteriorate as queries
approach one another.

\begin{proof}
With no remaining queries the assertion is immediate. Work first with one sign \(\sigma\), putting \(Z_0=M_{0j}=1\).
For keys \(k_{jr}\), exact aggregation asks for positive normalizers
\(Z_i\) common to all columns such that
\[
 M_{ij}:=Z_iP_{ij}=\frac1R\sum_{r=1}^R e^{\sigma a_i k_{jr}}
 \qquad(1\le i\le s).
\]
The normalizers can differ between the two signs. Define
\[
 L_i=(Z_i/Z_{i-1})^{1/h_i},\quad
 D_i=L_{i+1}/L_i,\quad
 r_{ij}=(M_{ij}/M_{i-1,j})^{1/h_i}.
\]
For \(1\le l\le s\) cancellation gives
\[
 \frac{r_{lj}^{a_l}}{M_{lj}}
 =\frac{P_{lj}^{a_{l-1}/h_l}}{P_{l-1,j}^{a_l/h_l}}
   \prod_{i<l} D_i^{a_i}.
 \tag{*}
\]
Indeed \(Z_l=\prod_{i\le l} L_i^{h_i}\).

\smallskip\noindent\textbf{Necessity.}
By log-convexity of the exponential average in its exponent,
\(r_{i+1,j}\ge r_{ij}\), hence \(D_i\ge B_i\).
For \(l\ge2\) use
\((\sum_r x_r^{a_l})^{1/a_l}\le
(\sum_r x_r^{a_{l-1}})^{1/a_{l-1}}\)
with \(x_r=e^{\sigma k_{jr}}\).
Rearrangement gives \(R\ge r_{lj}^{a_l}/M_{lj}\), also true at
\(l=1\) with right side one. For consecutive integer powers this
is the moment obstruction in Peled \cite[Theorem~1.8]{peled}
for odd degree. Here the nodes are positive. Substitution into
\((*)\) proves \(R\ge L_q(P)\).

\smallskip\noindent\textbf{Sufficiency.}
Choose \(U>1\) so \(U^{a_i}\ge2\) for all levels of both signs.
Let \(C>U\) be large depending only on the queries, and set \(A=C^2\).
On each nonempty list set \(D_i=A B_i\) and choose
\(L_1\) so large that every \(M_{ij}\ge8\) and \(r_{1j}\ge1\).
This is possible since the ratios \(D_i\) fix all \(L_i/L_1\).
Then
\[
 r_{i+1,j}/r_{ij}
 =D_i(P_{i+1,j}/P_{ij})^{1/h_{i+1}}
      (P_{i-1,j}/P_{ij})^{1/h_i}\ge A .
\]
Work separately in each column, suppressing \(j\). For each level set
\(y_l=C r_l\) and \(d_l=M_l/y_l^{a_l}\).
By \((*)\),
\[
 c_q/L_q(P)\le d_l\le C^{-a_l}.
\]
One can take \(c_q=\min_l C^{-a_l}A^{-\sum_{i<l}a_i}\) over
the two lists. For \(l=1\), \(d_1=C^{-a_1}\). The upper inequality follows from
\(M_l=\prod_{i\le l} r_i^{h_i}\le r_l^{a_l}\).
Take \(C\) large enough that \(\sum_l C^{-a_l}<1\) over both lists.
For \(R\ge C_q L_q(P)\) with \(C_q\) sufficiently large
we have \(Rd_l\ge4\) for every level.

At level \(l\) of sign \(\sigma\) use \(\lfloor Rd_l\rfloor\)
keys equal to \(\sigma\log(y_l u_l)\), with a separate variable
\(u_l\in[U^{-1},U]\) for each level of each sign. Set unused keys
to zero. Let \(F_i\) be the resulting exponential average for row
\(i\) divided by \(M_i\). The contribution from its own level is
between \(3u_i^{a_i}/4\) and \(u_i^{a_i}\). The opposite sign and
unused keys together contribute at most \(1/M_i\le1/8\), since
\(y_l u_l>1\). For \(l\ne i\) of the same sign the coefficient
of \(u_l^{a_i}\) is at most
\[
 \frac{M_l y_l^{a_i-a_l}}{M_i}
 \le\begin{cases}
 (C/A)^{a_i-a_l},&l<i,\\
 C^{-(a_l-a_i)},&l>i.
 \end{cases}
\]
This follows by expanding the intervening ratio product.
Since \(A=C^2\) and the levels are distinct, choosing \(C\)
sufficiently large initially makes the sum of these contributions
at most \(1/8\) uniformly on the cube. Hence \(F_i<1\) on its
lower face and \(F_i>1\) on its upper face. By Brouwer's theorem
the map \(u\mapsto u+\mathbf1-F(u)\) clipped to the cube has a
fixed point. The strict face inequalities force it into the interior,
where \(F_i=1\) for every row of both signs. The same \(R\) and
normalizers work in all columns.

\smallskip\noindent\textbf{Worst case.}
For \(l\ge2\), collect the powers of the entries in the formula
for \(L_q(P)\), using the maximizing column separately for each
\(B_i\). The factor \(P_{1j}^{a_1/h_1}\) from \(B_1^{a_1}\)
has exponent one, balancing the net exponent minus one of the
prefactor. All other ratios have net exponent zero. The total
positive exponent before any cancellations is
\[
 \frac{a_{l-1}}{h_l}+\frac{a_1}{h_1}
 +\sum_{i<l}\frac{a_i}{h_{i+1}}+
 \sum_{2\le i<l}\frac{a_i}{h_i}
 =\sum_{i=2}^l\frac{a_i+a_{i-1}}{h_i}.
\]
Thus each expression is bounded by \(K^{\beta_l}\).
On a list attaining the larger exponent, alternate the preferred symbol between
one and two, assigning it \(1-(m-1)\delta\) and every other symbol
\(\delta\). Use its preferred symbol in each maximum and in the last
prefactor. All positive exponents see the larger entry, and all
negative exponents the smaller, attaining \(K^\beta\). The case
\(\beta=0\) is immediate.
\end{proof}

\paragraph{A certificate for approximate replacement.}
With prescribed queries and a given number of copies, the lower bound
can also rule out an approximate fit by a single aggregated head.
Since each entry error is at most its row's total variation, mean
row tolerance \(\epsilon\) forces every candidate \(Q\) to satisfy
\[
 (P_{ij}-n\epsilon)_+\le Q_{ij}\le \min\{1,P_{ij}+n\epsilon\}.
\]
Before canceling factors in \(L_q\), use lower endpoints in numerators
and upper endpoints in denominators, keeping row zero fixed. Cumulative
products for the \(B_i\) give this lower bound on \(L_q(Q)\) in
\(O(nm)\) real arithmetic operations and power evaluations after sorting.
One can use individual row tolerances or minimize over a finite menu
of query assignments. Section~\ref{sec:stress} sharpens the bound on a
measured target by charging all rows to the same error budget.
\clearpage
\section{The number of heads at fixed accuracy}\label{sec:linear}

We return to \(m\) keys, one per symbol. For \(P\in\mathcal P_{n,m}\)
let \(r_\epsilon(P)\) be the smallest number of scalar heads, allowing
limits, whose convex mixture \(Q\) has mean row total variation
\[
 d_{\rm TV}(P,Q)=\frac{1}{2n}\sum_{i,j}|P_{ij}-Q_{ij}|
 \le\epsilon,\qquad
 W_\epsilon(n,m)=\max_{P\in\mathcal P_{n,m}} r_\epsilon(P).
\]
For one query a single head realizes any positive row by taking its
logarithms as keys. For any number of queries we can average \(r\)
independent dictionary draws of mean \(P\). The expected squared
Frobenius error is at most \(n/r\), hence the expected mean row TV is
at most \(\sqrt{m/r}/2\). This estimate budgets \(O_\epsilon(m)\)
heads even for a few rows, leaving open how many rows it takes to
make a linear cost unavoidable.

\paragraph{Two thresholds for the number of queries.}
The answer depends on the saving we seek. A factor tending to infinity
is easier to obtain than a fixed power of \(m\). Write \(u=\log m\)
and \(v=u^2/n\).

\begin{theorem}\label{thm:sublinear}
Fix \(0<\epsilon<1\) and write \(W=W_\epsilon(n,m)\).
For some \(c,C>0\) depending only on \(\epsilon\), for all \(m\ge3\),
\[
 m\exp\bigl(-C\exp(Cv)\bigr)
 \le W \le
 C m\exp\bigl(-c\min\{u,\exp(cv)\}\bigr).
\]
In particular,
\[
 \log\bigl(1+\log(1+m/W)\bigr)
 =\Theta_\epsilon\bigl(1+\min\{\log\log m,(\log m)^2/n\}\bigr).
\]
Finite heads with equal weights suffice for the upper bound.
The lower bound holds even for finite target mixtures.
\end{theorem}

Thus along any sequence with \(m\to\infty\), the worst budget is
\(o(m)\) if and only if \(n=o(\log^2 m)\).
For \(n\le c_\epsilon\log^2 m/\log\log m\) it is at most
\(m^{1-\delta_\epsilon}\) for some fixed \(\delta_\epsilon>0\)
and sufficiently large \(m\). For
\(n\ge C_\epsilon\log^2 m/\log\log m\) we have
\(\log W/\log m\to1\).
For example, at \(n\sim\log^2 m/\sqrt{\log\log m}\) both
\(W/m\to0\) and \(\log W/\log m\to1\).
\paragraph{Proof outline.}
Sampling is least efficient when the sampled rows have small supports,
so we keep the mass on frequently used keys and spread the rest over
larger sets. To preserve the two chains, we let groups of rows draw
from a common list of candidate keys. A band of support sizes used by
few rows leaves room to make the new sets nested, reducing the sample
size to order \(m/D\) for a gain \(D\) quantified below.

For the converse we mark random groups of columns in each row.
For each ordering, in most rows only a small fraction of each long
prefix or suffix is marked. Short ones can find the marks, but together
they touch too few columns to explain the target.
\begin{proof}[Proof of the upper bound]
Set \(\eta=\epsilon/20\), \(J=\lceil1/\eta\rceil\),
\(\gamma=1/(4J)\) and \(b=\lceil1+1/\eta\rceil\).
Fix \(a=\gamma/(4\log b)\), then choose \(c>0\) sufficiently small
in terms of \(\epsilon,a\). Given \(m,n\), the remaining parameters are
defined in the order \(D,L,F,k,g,s,M_0,N_0\), starting with
\[
 D=\exp\bigl(c\min\{u,\exp(cv)\}\bigr).
\]
We may assume \(v\) and \(m\) are sufficiently large and \(D\ge2\),
since otherwise \(D\) is bounded and linear sampling suffices.
Draw a dictionary matrix with
expectation \(P\), using only proper supports as in
Proposition~\ref{prop:scalar-vertices}. Denote its row supports by
\(F_i\) and write \(d_i=|F_i|\).

Among the \(J\) bands \((T,Tm^\gamma]\) with
\(T=Dm^{j\gamma}\), \(0\le j<J\), choose one for which the expected
fraction of rows with sizes in the band is at most \(\eta\).
Call supports of size at most \(D\) tiny, those of size at most \(T\)
small and those of size above \(Tm^\gamma\) large.
A discarded row is replaced by the full uniform row.

\smallskip\noindent\textbf{A common proposal distribution.}
For each draw put
\[
 e_j=\max\bigl(\{1/d_i:j\in F_i,\ d_i\le D\}\cup\{0\}\bigr),
 \qquad E_j=\mathbb E e_j,\qquad
 L=2\sum_{a=1}^{\lfloor D\rfloor}1/a .
\]
On either side of the cut the column at rank \(a\) from the endpoint
has \(e_j\le1/a\), with zero beyond rank \(\lfloor D\rfloor\).
Since \(\sum_j E_j\le L\), at most \(m/D\) columns can be heavy,
meaning \(E_j>LD/m\). Let \(M\) be the nonheavy columns with \(e_j>0\)
in this draw.

Discard the band and keep large rows. In each small row choose between
\(F_i\setminus M\) and \(F_i\cap M\) with probabilities proportional to
their sizes and condition on the chosen part. Leave first choices
unchanged. For row \(i\), discard the second choice if its unconditional
probability \(w_i\) is below \(\eta\). Otherwise let \(p_i\) be the
mean row conditional on that choice, so
\[
 w_i p_{ij}
 =\mathbb E\left[\frac{\mathbf1_{\{d_i\le T,\ j\in F_i\cap M\}}}{d_i}\right]
 \le E_j\mathbf1_{\{j\ {\rm nonheavy}\}} .
\]
Indeed on a marked column the bound holds by definition for a tiny row,
and \(1/d_i<1/D\le e_j\) for a larger row.
Thus we can replace every retained second choice by an independent
draw with mean \(p_i\) without changing the expectation.
Define \(\pi_j=E_j/L\) on nonheavy columns and zero elsewhere,
then spread the missing mass uniformly over all columns. We obtain
\[
 p_{ij}\le (L/\eta)\pi_j,\qquad \max_j\pi_j\le(D+1)/m .
\]

\smallskip\noindent\textbf{Conditioning on one proposal at a time.}
Set
\[
 F=2L/\eta,\qquad k=\lceil F\log(1/\eta)\rceil,
 \qquad g=\lfloor au/k\rfloor.
\]
Since \(k=O_\epsilon(1+\log D)\), choosing \(c\) sufficiently small
and \(m\) large ensures \(k\le au/2\). Partition the potential
second-choice rows into at most \(g\) groups of size at most
\(s=\lceil n/g\rceil\). For each nonempty group \(G\) replace the
proposal law by
\[
 \pi^G=\tfrac12\pi+\frac1{2|G|}\sum_{i\in G}p_i .
\]
Then \(p_i\le F\pi^G\) on the group and
\(\max_j\pi^G_j\le C_\epsilon LD/m\). The second term in
\(\pi^G\) controls how many rows accept a given proposal.

Independently of the dictionary draw, generate \(k\) independent
proposals from \(\pi^G\) per group. At each proposal \(j\), each row
\(i\in G\) accepts with probability \(p_{ij}/(F\pi^G_j)\), with fresh
independent coins. Generate these bits even after an earlier success.
Each row uses its first successful proposal, or the first proposal if
none succeeds. The latter event costs at most \(\eta\) in TV, since
as in the rejection sampler of Oufkir et al.\
\cite[Prop.~2.1]{oufkir}, each trial succeeds with probability \(1/F\) and has conditional
label law \(p_i\) given success.

For each proposal condition on its own set of accepting rows.
Different proposals, including their acceptance sets, are independent.
Thus conditioning on the entire list of sets gives the same conditional
law for this label as conditioning on its own set. The chosen index
in each row is determined by the list. It suffices to control the
conditional law at that chosen index.

Put \(M_0=\lceil 1+2s/(\eta F)\rceil\). Given the label \(j\)
and acceptance by a specified row, the expected number of other
acceptances is at most
\[
 \sum_{i\in G}\frac{p_{ij}}{F\pi^G_j}\le\frac{2s}{F}.
\]
This remains true conditional on failure of that row at every earlier
proposal. By Markov's inequality its first successful proposal has
more than \(M_0\) acceptances with probability at most \(\eta\),
counting only rows that succeed.
There are at most \(N_0=(ek)^{M_0}\) sets of size at most \(M_0\).
Indeed if \(M_0\le s\), use
\(\sum_{j\le M_0}\binom{s}{j}\le(es/M_0)^{M_0}\)
and \(M_0\ge s/k\), and otherwise use \(2^s\).
For each proposal replace its conditional label law by the uniform
law if the acceptance set has size above \(M_0\) or its probability
is below \(\eta/(kN_0)\). Among sets of size at most \(M_0\) the
latter event has probability at most \(\eta/k\) per proposal.
A union bound over a group's \(k\) proposals and the first-success
estimate show that the total TV cost per row, including failure,
is at most \(3\eta\). All resulting conditional atom probabilities
are bounded by
\[
 \frac{C_\epsilon LD kN_0}{\eta m}
\]
by Bayes' rule, increasing \(C_\epsilon\) if necessary.

\smallskip\noindent\textbf{Fitting the proposals into the band.}
There are at most \(gk\le au\) proposals across all groups.
Moreover,
\[
 \log N_0\le C_\epsilon\left(1+\frac{n}{au}\right)\log(ek),
 \qquad
 \log(ek)\le C_\epsilon+cv,\qquad \log(ek)=O_\epsilon(\log u).
\]
For the first inequality use \(g\ge au/(2k)\) and
\(k/F=O_\epsilon(1)\). For the second use
\(\log D\le c\exp(cv)\).
Thus \(\log N_0/u\le O_\epsilon(\log u/u)+
O_\epsilon((1/v+c)/a)\).
With \(a\) fixed, our choice of \(c\) makes the term proportional to
\(c/a\) arbitrarily small. The other terms vanish as \(v,m\) grow.
Since \(\log D\le cu\), we obtain
\[
 b^{gk}\le m^{\gamma/2},\qquad
 C_\epsilon LD kN_0/\eta\le m^{\gamma/2},
 \qquad D\le m^{1/8}.
\]
Number the proposals across all groups.
Set \(h_l=\lceil 2T/\eta\rceil b^{l-1}\) for proposal \(l\).
Then \(\sum_l h_l=O_\epsilon(Tm^{\gamma/2})=o(Tm^\gamma)\).
Since \(Tm^\gamma\le Dm^{1/4}\), the conditional atom bound is at
most \(1/h_l\) for large \(m\). Multiply the law by \(h_l\). The unit cube sliced at
coordinate sum \(h_l\) has only zero-one vertices, since a vertex
cannot have two fractional entries. Dividing back realizes the law
as the mean of a uniform row on a random set \(S_l\) of size \(h_l\). On each retained second
choice use the uniform row on its assigned set. The resulting auxiliary
table \(Q\) satisfies \(d_{\rm TV}(\mathbb E Q,P)\le5\eta\),
including both types of discarded rows.

\smallskip\noindent\textbf{Restoring the chains.}
Let \(U,V\) be the unions on the two sides of the retained first-choice
supports, each of size at most \(T\). Put \(C_l=S_l\setminus(U\cup V)\)
and \(C=\bigcup_l C_l\). Replace an assigned row at proposal \(l\) by
the uniform row on \(U\cup\bigcup_{a\le l}C_a\).
This costs at most \((2T+\sum_{a<l}h_a)/h_l\le2\eta\) in TV.
To each large support on the first side add \(C\), and from each large
support on the other side remove \(C\), at cost at most
\(|C|/(Tm^\gamma)\le\eta\). Each large support already contains
all retained first-choice supports on its side. The modified supports
therefore give two disjoint chains, with full uniform rows allowed.
The resulting dictionary matrix \(A\) satisfies
\(d_{\rm TV}(A,Q)\le2\eta\).

\smallskip\noindent\textbf{Sampling.}
A first choice from a tiny row uses only heavy columns. Its contribution
to \(\sum_j\sqrt{\mathbb E Q_{ij}^2}\) is at most \(\sqrt{m/D}\)
by Cauchy--Schwarz. On the complementary event the total expected
squared norm, including its probability, is at most \(2/D\).
Indeed, discarded, large and proposal rows have squared norm at most
\(1/D\). A first choice from a support of size \(d>D\) with \(z>0\)
unmarked columns contributes \((z/d)(1/z)=1/d\) given the draw.
Subadditivity of the square root and a second use of Cauchy--Schwarz
now give, for averages of \(r\) independent copies,
\[
 \mathbb E d_{\rm TV}(\bar A,P)
 \le7\eta+\frac{1+\sqrt2}{2}\sqrt{\frac{m}{rD}} .
\]
Take \(r=\lceil 10m/(\eta^2 D)\rceil\) and approximate the selected
dictionary matrices by finite heads, using the strict slack.
\end{proof}

\begin{proof}[Proof of the lower bound]
Here \(b,L\) are new parameters. Fix a small \(\delta>0\) and an
integer \(b\ge2\) with \(1-1/b-5\delta>\epsilon\). Choose \(L_0,A\)
large enough in terms of \(\delta\) and put \(L=\lceil L_0\exp(A v)\rceil\).
Put \(B_0=L b^{L-1}\). We prove \(W\ge c_\delta m/(LB_0)\),
which suffices since \(\log(LB_0)=O_b(L)\). For \(m<2B_0\)
this is trivial. Otherwise take \(H=\lfloor m/B_0\rfloor\),
\(R=\lfloor m/(HL)\rfloor\ge b^{L-1}\) and \(B=LR\).
Use \(H\) blocks of \(L\) groups of \(R\) columns. Independently
in each row and block mark one uniformly random group. Unused
columns are unmarked.

For each block and shift \(0\le z<R\), select \(b^{j-1}\)
consecutive labels of group \(j\), starting at \(z\) cyclically.
In each row take the uniform law on all selected labels up to and
including the marked group of this block. These supports are nested.
Averaging over blocks and shifts gives a target \(P\) with mass
at least \(1-1/b\) on the marks in each row. The shifts give
\(\max P_{ij}\le1/(HR)\le 2L/m\).

\smallskip\noindent\textbf{A bound for long prefixes.}
Fix \(t\) rows and a length \(l\ge B\). Suppose a common set of \(l\)
columns has more than \(\delta l\) marks in each of these rows. At least \(\delta l/2\) of these columns have at least
\(\delta t/2\) marks among those rows, by counting all marks in the
rectangle. Consequently at least \(q=\lceil\delta l/(2B)\rceil\)
different blocks each have a symbol appearing at least
\(\delta t/2\) times. For a fixed block this has probability at most
\[
 L\left(\frac{2e}{\delta L}\right)^{\delta t/2}
 \le\exp(-\kappa t\log L)
\]
for \(L\ge L_0\), \(t\ge t_0(\delta)\), and some
\(\kappa=\kappa(\delta)>0\). The first bound follows by choosing
the symbol and \(\lceil\delta t/2\rceil\) rows.
Independence across blocks and a union bound over rows and blocks
give a failure probability at most
\[
 \exp\left(t\log(en/t)+q\log m-\kappa tq\log L\right).
\]
If \(q>H\) failure is impossible. Set
\[
 t_l=\left\lceil t_0+
 \frac{8u}{\kappa\log L}
 + en\exp\left(-\frac{\kappa\delta l\log L}{8B}\right)
 \right\rceil.
\]
For \(t=t_l\le n\) the first two positive terms are bounded
respectively by \(\kappa tq\log L/4\) and
\(\kappa tq\log L/8\). Hence the failure probability is at most
\(m^{-5q}\). For \(t_l>n\) the row count alone suffices.

Apply this simultaneously to the lengths
\(l_j=\min(2^j B,m)\), starting at \(j=1\) and stopping on
first reaching \(m\). With positive probability every such length
satisfies the bound for every column set. Fix such a realization.
For any ordering of the columns, rounding a length upwards to this
grid shows that, except on at most \(2\sum_j t_{l_j}\) rows,
every prefix and suffix longer than \(B\) has marked fraction at most
\(2\delta\). The fraction of exceptional rows is at most
\[
 O_\delta\left(\frac{u^2}{n\log L}\right)
 +2e\sum_{j\ge1} L^{-\kappa\delta 2^{j-1}/8}.
\]
Here \(l_j\ge2^{j-1}B\), and \(\log L\le u\) since \(L\le B\le m\).
The first term is at most \(O_\delta(1/A)\) and the second can be
made arbitrarily small by choosing \(L_0\) large. Make their sum
at most \(\delta\).

\smallskip\noindent\textbf{Testing an arbitrary mixture.}
Given \(r\) competing heads, erase all marks in the first and last
\(B\) columns of each of their orders. Short prefixes and suffixes
now score zero, while the exceptional-row estimate applies to each
head separately. Each row is monotone in one direction, even in a limit after
passing to a common order and signs along a subsequence. By the
prefix decomposition in Theorem~\ref{thm:scalar-trace} the average score of each head is at
most \(3\delta\), hence so is the score of the mixture.
The target loses at most \(2Br/(HR)=2Lr/H\), which is at most \(\delta\)
if \(r\le\delta m/(4LB_0)\). Thus the score gap is at least
\(1-1/b-4\delta>\epsilon+\delta\). The test has entries in
\([0,1]\), so it also lower-bounds mean row TV. Approximating each
generating matrix by a finite head to error below \(\delta\) preserves
the strict separation. Using a single positive query per distinct
prefix in each approximating head and sufficient precision, we retain
\(\max P_{ij}\le3L/m\) and at most \(L\) distinct rows per generating head.
Indeed for levels \(j=1,\ldots,L\) take key \(-t^{2j-1}\)
on the selected labels of group \(j\), key \(-t^{2L+1}\) elsewhere
and query \(t^{-2j}\) at level \(j\), with \(t\) large.
At
\(n\sim\log^2m/\sqrt{\log\log m}\), even
\(L=(\log m)^{o(1)}\) therefore allows a head count with logarithm
asymptotic to \(\log m\).
\end{proof}
\section{Testing a proposed scalar replacement}\label{sec:app}

\subsection{Repeated requests for the same columns}
Let \(\mathcal E\) be the relaxation consisting of all row-stochastic
matrices satisfying \eqref{eq:harmonic} for every subset. Set \(B_0=0\)
and \(b_k=B_k-B_{k-1}=1/\lceil k/2\rceil\). Although Corollary~\ref{cor:LP}
tests the full hull for small tables, at larger sizes we would like a
quick estimate of the distance to \(\mathcal E\). Sorting column maxima
discards all but one request per column, so we sort the remaining entries too.

\begin{proposition}[Distance by sorting]\label{prop:layer}
For a row-stochastic target \(R\), let \(a_{hj}\) be the \(h\)-th largest
entry of column \(j\). Sort the \(m\) numbers in each resulting row in
decreasing order, denoted by \(a_{h,k}^{\downarrow}\). Then
\begin{equation}\label{eq:layers}
 \min_{P\in\mathcal E} d_{\rm TV}(R,P)
 =\frac1n\sum_{h=1}^n\max_{0\le s\le m}
 \left(\sum_{k=1}^s a_{h,k}^{\downarrow}-B_s\right).
\end{equation}
The right side is a lower bound for the scalar hull. It is exact there
for every deterministic target, including those with repeated labels.
\end{proposition}
\begin{proof}
Call \(z\ge0\) feasible if \(z(S)=\sum_{j\in S}z_j\le B_{|S|}\) for every
\(S\). Take \(z_j=\max_i P_{ij}\). The total mass that must move is at least
\(\sum_{ij}(R_{ij}-z_j)_+=\sum_{hj}(a_{hj}-z_j)_+\).
Each inner sum dominates \(a_h(S)-B_{|S|}\) for every \(S\).

We attain the maximum over \(S\) at each level \(h\) simultaneously. Start at \(z=0\). For
\(h=n,n-1,\ldots,1\), visit each coordinate once, increasing it as far as
feasibility and \(z_j\le a_{hj}\) permit. The ceilings only increase.
Tight sets are closed under union, since \(S\mapsto B_{|S|}\) is submodular
by the decreasing increments \(b_k\). Every deficient coordinate lies
in a tight set. No later increase can affect a tight set. Thus at the
end of the pass, for the union \(T\) of tight sets, the deficit is
\(a_h(T)-B_{|T|}\) and stays so. One last pass with all ceilings one
makes the full set tight. Indeed a coordinate at one is itself tight.
Clip each row of \(R\) at \(z\) and redistribute the removed mass within
that row under the caps. This is possible since \(\sum z_j=B_m\ge1\).

For a deterministic target, order the labels by decreasing request counts
\(d_k\). Summing \eqref{eq:layers} gives \(1-\sum_k d_k b_k/n\).
Place odd and even ranks on opposite sides, counting from the endpoints.
Each row uses the shortest prefix from its end containing its label.
Theorem~\ref{thm:scalar-trace} gives this limiting head, with success
probability \(b_k\) on each request for rank \(k\).
\end{proof}

For \(t\) copies of each of three distinct requests the exact error is
\(1/6\), while the first term alone gives \(1/(6t)\).
The sorting cost is \(O(nm(\log n+\log m))\).
A zero result can still hide a strict obstruction. For rows
\(e_1,e_2,(e_3+e_4)/2\) the test returns zero, yet the true distance is
\(1/9\). On a generator,
\(P_{11}+P_{22}+P_{33}+P_{34}\le8/3\).
If either of the first two requested singletons is missing, the sum is at
most \(5/2\). Otherwise the two endpoints are occupied and the last row
puts at most \(2/3\) on \(\{3,4\}\). Replacing the last row by
\(u_{\{1,3,4\}}\) attains the bound.
\subsection{Compensation by the other heads}\label{sec:out}
Even a large distance to \(\mathcal E\) might have no effect on the output.
For instance, if all values coincide, every routing gives the same result.

Write \(R_g\) for the original attention table of head \(g\) and
\(V_g\) for its value matrix \emph{after} multiplication by the corresponding
block of the output projection. The reference output is
\(D=\sum_g R_gV_g+\mathbf1\beta^\top\), including its bias.
Keeping the input, all \(V_g\) and the bias fixed, replace the routing
of head \(h\) by \(P_h\in\mathcal P_{n,m}\). To allow compensation, let heads
in \(G\), excluding \(h\), choose arbitrary row-stochastic \(P_g\) while
the rest stay fixed. Write \(\widehat D\) for the new output.

\begin{theorem}[Output error with compensation]\label{thm:out}
Take any test matrix \(U\) of the shape of \(D\), with \(\|U\|_F\le1\),
and any \(a\in\R^n\). Put
\[
 A_g=UV_g^\top,\qquad C=A_h-a\mathbf1^\top,\qquad
 c_j=\sum_i(C_{ij})_+,\qquad
 L_g=\sum_i\max_j(A_g)_{ij}-\langle A_g,R_g\rangle .
\]
With \(c^\downarrow\) sorted in decreasing order,
\begin{equation}\label{eq:out}
 \|D-\widehat D\|_F\ \ge\
 \left(\langle C,R_h\rangle-\sum_{k=1}^m b_k c_k^\downarrow
                 -\sum_{g\in G}L_g\right)_+ .
\end{equation}
Maximizing the right side over \(U,a\) gives the exact minimum output
error when \(P_h\) ranges over the harmonic relaxation \(\mathcal E\).
\end{theorem}
\begin{proof}
Pair \(D-\widehat D\) with \(U\). Each compensating head can reduce this
pairing by at most \(L_g\), attained by picking a maximizing column in each
row. The target head contributes \(\langle C,R_h-P_h\rangle\) since both
tables have unit row sums. With \(z_j=\max_i(P_h)_{ij}\), summation by parts
in decreasing order of \(c\) gives
\[
 \langle C,P_h\rangle\le \sum_j c_j z_j\le\sum_k b_k c_k^\downarrow .
\]
Cauchy--Schwarz proves \eqref{eq:out}.

For equality in the relaxed problem, maximize \(\langle A_h,P\rangle\)
under \(0\le P_{ij}\le z_j\), feasible caps as in Proposition~\ref{prop:layer},
and unit row sums. Dualize only the row sums with multipliers \(a_i\).
For fixed caps, filling precisely the positive entries of \(C\) up to the caps
gives \(\sum_j c_jz_j\). The optimum over caps assigns \(b_k\) in decreasing
order of \(c\). Linear programming duality therefore gives the support
value \(\min_a(\sum_i a_i+\sum_k b_k c_k^\downarrow)\).
The relaxed output set is compact and convex. If \(D\) lies outside it,
choose \(U\) along the unit residual from its nearest point to \(D\).
The projection inequality makes that point a maximizer of the pairing with
\(U\), giving equality. If \(D\) lies inside, use \(U=0,a=0\).
\end{proof}

By Theorem~\ref{thm:scalar-trace}, substituting
\(\max_{T\in\mathcal D_{n,m}}\langle C,T\rangle\) for
\(\sum_k b_kc_k^\downarrow\) gives the exact scalar-hull distance upon
maximization. The offsets cancel and the same projection argument applies.

\paragraph{A test without optimization.}
Form \(X_g\) by subtracting the mean row vector of \(V_g\) from each row. Let
\(M_g=X_g^\top X_g\), and \(\bar R_h\) the matrix repeating the mean row of \(R_h\).
For the output bounds on 64-token windows in Section~\ref{sec:native},
we set \(a_i\) to the eighth largest entry in row \(i\) of \(A_h\), using
\(U=U_0/\|U_0\|_F\) with
\[
 U_0=(R_h-\bar R_h)X_h
 \left(M_h+\frac{\operatorname{tr}M_h}{m}I+
              m\sum_{g\in G}M_g\right)^{-1}.
\]
Use zero if \(X_h=0\) or \(U_0=0\). The last term penalizes directions
along which the other heads could offset the change.
\subsection{A choice between heads in a pretrained layer}\label{sec:native}
We use \href{https://huggingface.co/google/bert_uncased_L-2_H-128_A-2}{Google BERT Tiny}
(two layers, two heads each) and
\href{https://huggingface.co/gaunernst/bert-mini-uncased/tree/main}{gaunernst BERT Mini}
(four layers, four heads each) \cite{turc}.
From the first narrative sentence of
\href{https://www.gutenberg.org/ebooks/11}{\emph{Alice's Adventures in Wonderland}},
\href{https://www.gutenberg.org/ebooks/1342}{\emph{Pride and Prejudice}} and
\href{https://www.gutenberg.org/ebooks/1661}{\emph{The Adventures of Sherlock Holmes}},
we take consecutive windows of 62 uncased WordPieces and add the two
special tokens. All indices start at one. We explored choices of
witnesses, heads and fits on windows through 80. The comparison below
uses windows 81--104 of each book, giving 72 dependent observations. With all 64 positions visible, each teacher table is
the model's own \(\operatorname{softmax}_{\rm row}(QK^\top/8)\).

\paragraph{Screening every head.}
Of \(72\cdot20=1{,}440\) head--input pairs,
\eqref{eq:layers} rules out mean row TV at most \(0.05\) for 867,
including 865 detected by column maxima alone. For output error we divide
\eqref{eq:out} by \(\|D\|_F\). At \(10\%\) all 273 exclusions with the
other heads fixed and all 217 with compensation come from five Mini heads.
For (layer, head) pairs \((1,2),(2,1),(3,1),(3,3),(4,2)\) the respective
counts out of 72 are \(72,72,72,56,1\) and \(72,72,71,2,0\).
For the other 15 heads the output test is inconclusive on every window.
The contrast is particularly clear for Mini layer 2 head 3, where every
window rules out a scalar mixture at \(5\%\) mean row TV, yet none
gives an output exclusion at \(10\%\).

\newpage
\begin{center}
\small
\begin{tabular}{@{}llrrrr@{}}
\toprule
Mini layer 2 & Quantity & Minimum & Mean & Maximum & Above \(20\%\)\\
\midrule
Head 1 alone & Lower bound & 23.51\% & 29.25\% & 33.08\% & 72\\
Head 1 with compensation & Lower bound & 17.66\% & 22.06\% & 25.30\% & 66\\
\midrule
Head 4, uniform & Measured error & 23.09\% & 28.01\% & 34.01\% & 72\\
Head 4, one scalar & Measured error & 13.98\% & 18.91\% & 24.60\% & 19\\
Head 4, four scalars & Measured error & 11.00\% & 14.69\% & 20.27\% & 1\\
Head 4, single \(d=4\) & Measured error & 10.65\% & 13.13\% & 19.39\% & 0\\
\bottomrule
\end{tabular}
\captionof{table}{Relative error of the full projected attention output.
Each window has equal weight. Only head 4 changes in the lower four rows.
Figure~\ref{fig:decision} shows the two bounds and the four-scalar fit.
That fit falls below the compensated bound for head 1 on 70 of 72 windows.}\label{tab:choice}
\end{center}

\paragraph{Uniform attention as a baseline.}
Substituting uniform attention for one head at a time in Mini layer 2
gave mean output errors of \(62.40\%,42.83\%,53.22\%\) and \(28.01\%\)
in head order. By this measure head 4 was easiest to replace on every window.

For head 4 we average four tables
\(\operatorname{softmax}_{\rm row}((Qu_r)(Kv_r)^\top)\) with equal weights.
On windows 1--32 of each book we fit the eight 64-vectors by 150 iterations
of L-BFGS-B on the sum of squared relative output errors, starting from a
rank-one singular value decomposition with a small perturbation
(\texttt{fitted.py}). Freezing this fit across all evaluation windows
roughly halves the mean output error relative to uniform attention.
Yet the routing still differs substantially, with mean row TV averaging
\(22.51\%\) and reaching \(28.30\%\) on Alice window 98.
Although 71 windows meet the \(20\%\) output budget, all 72 exceed
\(5\%\) TV.

\paragraph{Comparison with one width-four head.}
The four scalar components use enough query and key coordinates for
a single ordinary head of width four. In a post hoc comparison we fit
\(\operatorname{softmax}_{\rm row}(QA^\top B K^\top/2)\),
\(A,B\in\R^{4\times64}\), using the same windows, objective and 150
iterations. We take the mixture's starting vectors as rows of \(A,B\)
and divide both factors by \(\sqrt2\), so the initial scores equal the
average of the four initial scalar score matrices before normalization.
This ordinary head gives lower output error on 69 windows and reduces
the mean from \(14.69\%\) to \(13.13\%\). Mean row TV also falls on
every window, averaging \(19.59\%\).

Starting from four singular directions of the whitened score approximation
gives \(13.24\%\) mean output error. Both width-four fits meet \(20\%\)
on every window, while a single scalar fitted from the leading singular
direction meets the mean budget but misses on 19 windows.

Both four-coordinate designs fit 512 coefficients, although the mixture
evaluates four softmaxes where the ordinary head evaluates one. Folding
the coefficients into the affine maps leaves \(2{,}056\) query and key
parameters including biases for this head, with value width 64. The four
projections in the attention sublayer then contain \(232{,}328\) parameters
in place of \(263{,}168\). We measured neither latency nor downstream
accuracy.

For head 1 the same two width-four fits give mean errors of
\(38.91\%\) and \(40.23\%\), respectively. These fits carry no optimality
guarantee, and the lower bounds in Table~\ref{tab:choice} apply only
to scalar mixtures. The advantage of a single softmax on head 4 also
depends on the target. In Appendix~\ref{app:comparison} each design
realizes one of two eight-token targets exactly and must exceed \(20\%\)
error on the other with the same fixed projected values.

\paragraph{Numerical checks.}
The integer checks treat floating-point inputs as exact binary rationals
and renormalize each attention row exactly, holding the projected values
and reference output including bias at their computed values. This excludes
inference rounding. An independent Transformers forward pass reproduced
all 936 pairs of output and routing errors in the comparison files within
\(10^{-12}\). We also checked the folded projections directly and archived
Alice window 81 for head 1.

\newpage
\subsection{Four-token targets beyond the harmonic test}\label{sec:local}
For small tables the full hull gives decisions beyond the relaxation.
Following the value-relation idea
in MiniLM \cite[Sec.~3]{minilm}, we form a local target
\[
 R=\operatorname{softmax}_{\rm row}(V_B V_B^\top/8),
 \qquad V_B\in\mathbb R^{4\times64}.
\]
Here \(V_B\) contains four contextual value vectors from one head.
We normalize inside each block, both to construct this distillation
target and to evaluate each student head before mixing. The encoder
itself uses query--key attention over the full window.

After exploring full windows, we selected windows 9--32 of each book
and divided the first 60 content tokens of each into 15 disjoint blocks.
Using all layers and heads gives 21,600 targets across the two models.
The diagonal check \(\operatorname{tr}(R)>3\) excludes 21,177 and the
harmonic test adds 64. For the remaining 359 the full hull separates
281 impossible targets from 78 finite realizations.

\begin{center}
\small
\begin{tabular}{@{}lrrrrr@{}}
\toprule
& & \multicolumn{2}{c}{Outside free hull} & \multicolumn{2}{c}{Inside free hull}\\
\cmidrule(lr){3-4}\cmidrule(l){5-6}
Model & Total & Harmonic & Further separation & No common order & Common order\\
\midrule
Tiny & 4,320 & 4,245 & 60 & 8 & 7\\
Mini & 17,280 & 16,996 & 221 & 56 & 7\\
\midrule
Both & 21,600 & 21,241 & 281 & 64 & 14\\
\bottomrule
\end{tabular}
\captionof{table}{Exhaustive classification of stored four-token targets.
A common order may be chosen separately for each target, but must then hold
across all heads representing that target.}\label{tab:cases}
\end{center}

\paragraph{Verification protocol.}
A NumPy implementation reads FP32 tensors and computes in FP64 without
dropout. We independently recomputed all blocks with the Hugging Face
\texttt{BertModel} and \texttt{BertTokenizer} in Transformers 4.57.3
(PyTorch 2.9.1, FP64, CPU). The largest entry difference was below \(6\cdot10^{-15}\).
The exact inputs to the verification step are the stored decimal entries,
interpreted as rationals and divided by their exact row sums. Linear programming
proposes candidate bases or separating functionals. Rational arithmetic verifies
the weights, every reconstructed entry and every separating inequality on all
9,165 four-by-four generators, including the 2,248 vertices. Of the 78 feasible
targets, 76 have strictly positive coordinates in a full-dimensional simplex
and two have an explicit positive uniform component. Hence all 78 admit finite
mixtures. Testing the 12 orders up to reversal resolves the last two columns
of Table~\ref{tab:cases}. At the tolerance \(0.0114\) of the next example,
the harmonic bound excludes 21,060 targets and \eqref{eq:tv} adds 255,
for a total of 21,315. This tolerance was chosen after inspection.

\paragraph{One decision with finite parameters.}
For Mini layer 2, head 2, Holmes window 15, block 2 (one-based indices),
the target to six decimal places is
\[
 R\simeq\begin{pmatrix}
 .970395&.000002&.022997&.006605\\
 .000014&.999919&.000032&.000036\\
 .534563&.000129&.401472&.063836\\
 .449510&.000414&.186900&.363176
 \end{pmatrix}.
\]
It is one of six interior targets for which the four-token tied inequality
in Section~\ref{sec:example} gives a strict exclusion. Using the order
\((2,4,3,1)\) for the simultaneous relabeling in that inequality gives a
violation greater than \(0.203307\). The coefficient range is two in each row,
so \eqref{eq:tv} gives a mean TV error above \(0.025413\) for any tied scalar mixture.

The minimum mean TV over the union of the closed common-order hulls is exactly
\[
 \frac{\delta}{4}=0.0219827305\ldots,\qquad
 \delta=\frac{R_{44}-R_{43}-R_{42}}{2}.
\]
If either column 1 or 2 is interior, its probability cannot exceed \(1/2\),
costing more than \(\delta\) in the corresponding row alone.
Up to reversal the remaining orders are \(1342\) and \(1432\).
In \(1342\) every row satisfies \(p_4\le p_3+p_2\) by monotonicity in
each head. Thus row 4 costs at least \(\delta\) by the coefficient range
of two. Moving exactly \(\delta\) from column 4 to column 2 of that row
gives a matrix satisfying \eqref{eq:test} in order \(1342\), checked
rationally. For \(1432\), \(p_3\le p_4+p_2\) costs over \(0.168\)
in row 3. At finite parameters \(p_4<p_3+p_2\) in \(1342\), so the
infimum is unattained for finite common-order mixtures. Here are three heads
using two distinct key orders, in the original labels.
\begin{center}
\small
\begin{tabular}{@{}cll@{}}
\toprule
Weight & Query vector & Key vector\\
\midrule
.6088 & \((200,-2,2.152793,.018480)\) & \((1.784661,-200,1.768676,-1.147109)\)\\
.2494 & \((200,-2,.017306,7.801166)\) & \((1.005529,-200,.114540,.987194)\)\\
.1418 & \((200,-2,9.136858,1.018822)\) & \((3.450867,-200,-4.194116,2.596365)\)\\
\bottomrule
\end{tabular}
\end{center}
These finite parameters give mean TV below \(0.0114\). We bound exponentials as in
Section~\ref{sec:example}, using reciprocals for upper bounds and the stored target at full precision.
We selected this case for its large tied violation. The parameters span a large range.

\paragraph{Sharing projections across six blocks.}
The six interior Mini targets violating the tied inequality can share
linear projections because their stacked value matrix \(X\in\R^{24\times64}\)
has row rank 24 by an integer minor check. Each target lies strictly
inside a verified simplex of 13 limiting heads, so we can perturb them
to finite heads and recompute positive weights. The weights partition
\([0,1]\) for each block, and the common refinement has at most
\(1+6\cdot12=73\) intervals. On each interval stack the six selected
query vectors into \(q\) and the keys into \(k\), then solve \(Xu=q,Xv=k\).
Weighting each head by the interval length and normalizing separately in
each block interpolates all six targets exactly, with no generalization claim.

\subsection{The cost of fixing four queries}\label{sec:stress}

Theorem~\ref{thm:moments} guarantees that enough keys per value let one
head fit a positive target with any distinct nonzero queries. To see
whether this is a practical substitute for refitting the queries, keep
the Holmes block and the tolerance achieved by three heads. We choose
\(1,2,3,4\) independently of BERT and allow the best assignment to rows.
Each symbol's unnormalized weights are then the first four power sums
of the same numbers \(e^{k_{jr}}\), so the rows are coupled both by
the moment constraints and by the shared error budget.

\begin{proposition}[A four-symbol separation]\label{prop:copycost}
Let \(R\) be any row-stochastic table within \(10^{-6}\) entrywise of the
matrix printed in Section~\ref{sec:local}. Give each symbol \(N\) positions,
with arbitrary keys shared across rows. Apply softmax to the scores
\(q_i k_{jr}\) over all positions, without biases, and sum probabilities
by symbol. To reach mean row TV at most \(0.0114\), every permutation
of the queries \(1,2,3,4\) requires
\[
 N\ge 151{,}552{,}772{,}968 .
\]
With free queries, \(N=52\) suffices for the same target.
\end{proposition}

\begin{proof}
\textbf{A common budget.}
Order rows by increasing query and relabel columns by the same
permutation. Work in millionths, writing \(S=10^6\), \(M\) for the
printed table multiplied by \(S\), and \(Q\) for the candidate in the same
units, all in this order. In row \(i\), the positive changes from \(SR\)
to \(Q\) sum to \(e_i\), as do the absolute negative changes. Thus
\(\sum_i e_i\le B=45{,}600\). Each true entry in these units differs
from its printed value by at most one.

The last level of Theorem~\ref{thm:moments} gives
\begin{equation}\label{eq:momentcost}
 N\ge\frac{Q_{11}^2}{Q_{21}}\,B_2^2
 \left(\frac{Q_{33}^2}{Q_{23}Q_{43}}\right)^3
 \frac{Q_{44}^3}{Q_{34}^4},
 \qquad B_2=\max_j\frac{Q_{2j}^2}{Q_{1j}Q_{3j}} .
\end{equation}
To see the cancellation, write \(T_{ij}=\sum_r\exp(i k_{jr})\) and apply
\(T_{ij}^2\le T_{i-1,j}T_{i+1,j}\) at levels \(1,2,3\) in columns
\(1,j,3\), respectively. Raising these inequalities to powers \(1,2,3\)
and multiplying by \(T_{44}^3\le T_{34}^4\) leaves \(T_{01}=N\) as the
only zeroth moment. The row normalizations have identical powers
\(2,4,6,3\) on both sides, so they cancel before we maximize over \(j\).

\smallskip\noindent\textbf{Twenty-three orders.}
Using \(j=2\) in the maximum gives diagonal powers \(\alpha=(2,4,6,3)\)
and denominator powers \(p=(2,1,3,2,4,3)\) on entries \(12,21,23,32,34,43\).
Let \(d\) be the diagonal of \(M\) minus one and \(a\) those six entries
of \(M\) plus one. The numerator is at least \(\prod_i(d_i-B)^{\alpha_i}\),
while the denominator is at most \(\prod_j(a_j+x_j)^{p_j}\) for some
\(x_j\ge0\) with \(\sum_j x_j\le B\). To use this shared budget, take
\(t=11500\), \(z_j=\max(a_j,tp_j)\) and \(s=\sum_j(z_j-a_j)-B\).
Concavity of the logarithm gives
\[
 \sum_j p_j\log\frac{a_j+x_j}{z_j}
 \le\sum_j\frac{p_j}{z_j}(a_j+x_j-z_j)
 \le\frac1t\sum_j(a_j+x_j-z_j)\le-s/t .
\]
In the second step either \(p_j/z_j=1/t\) or \(a_j=z_j\) and \(x_j\ge0\).
Direct substitution gives \(s\ge384\) for all orders except \(2431\).
Using \(\exp(s/t)\ge1+s/t\), we obtain in each of these 23 cases
\[
 N\ge(1+s/t)\,\frac{\prod_i(d_i-B)^{\alpha_i}}{\prod_j z_j^{p_j}}
 >312{,}783{,}659{,}069 .
\]

\smallskip\noindent\textbf{Three columns in order \(2431\).}
Since row 1 places almost all its mass in column 1, the other three
columns share very little. Averaging the ratios defining \(B_2\) over
columns \(2,3,4\) with weights proportional to \(Q_{1j}\) gives
\[
 B_2\ge \frac{\sum_{j=2}^4 Q_{2j}^2/Q_{3j}}{S-Q_{11}},
 \qquad S-Q_{11}\le82+e_1 .
\]
For \(j=2,3,4\) the rounding bounds \(L_j=M_{2j}-1\) and \(U_j=M_{3j}+1\)
give \(L=(363175,186899,449509)\) and \(U=(63837,401473,534564)\).
With \(x_j=(L_j-Q_{2j})_+\) we have \(\sum_{j=2}^4 x_j\le e_2\),
so using \(U_j\ge U_2\) yields
\[
 \sum_{j=2}^4\frac{Q_{2j}^2}{Q_{3j}}
 \ge \frac{U_2}{U_2+e_3}\sum_{j=2}^4\frac{(L_j-x_j)^2}{U_j}
 \ge \frac{(363175-e_2)^2+K}{63837+e_3},
 \quad K=U_2\sum_{j=3}^4\frac{L_j^2}{U_j}.
\]
The quadratic sum is minimized by taking \(x_2=e_2\). Throughout the
budget its marginal decrease in column 2 dominates both others, since
\((L_2-B)/U_2>\max_{j=3,4}L_j/U_j\). Likewise
\(Q_{21}Q_{23}^3\le(415+e_2)186901^3\), since the log product increases
fastest in column 1 even after the full increase there,
\(1/(415+B)>3/186901\).

Inserting these bounds into \eqref{eq:momentcost} gives
\[
 N\ge H(e)=
 \frac{(999918-e_1)^2\big((363175-e_2)^2+K\big)^2
       (401471-e_3)^6(970394-e_4)^3}
 {(82+e_1)^2(415+e_2)186901^3(63837+e_3)^2
  (534564+e_3)^4(22998+e_4)^3}.
\]
The function \(\log H\) is separable and convex on \([0,B]^4\).
Indeed \(2\log(x^2+K)\) has second derivative at least \(-4/x^2\)
for \(x>0\). Thus sufficient curvature checks in rows \(1,2,3,4\) are
\[
 999918-B>82+B,\qquad 363175-B>2(415+B),
\]
\[
 2(401471-B)^2>6(63837+B)^2,\qquad 970394-B>22998+B .
\]
At \(y=(22479,11854,0,11267)\) put \(g=-\nabla\log H(y)>0\) and
\(\Delta=B\max_i g_i-g\cdot y\). The tangent inequality and
\(g\cdot e\le B\max_i g_i\) give
\[
 H(e)\ge H(y)\exp(-\Delta)\ge H(y)(1-\Delta)
 >151{,}552{,}772{,}967 .
\]
The last comparison is rational, as are the 23 substitutions above.
Integrality of \(N\) proves the claim.

\smallskip\noindent\textbf{A construction with free queries.}
In the original order take queries \((-D,D,-1,1)\), \(D=10^4\).
For each sign \(\sigma\), write \(p,v\) for the target rows at
\(\sigma D,\sigma\), and form \(z\) by raising \(v_2\) to \(1/47\) at
the expense of \(v_1\). For each symbol \(j\) take one key
\(\sigma(12+D^{-1}\log p_j)\) and 25 keys \(\sigma(12+\log w_j)\),
where \(w_j=(48z_j-1)/25\), giving 52 positions across the two signs.

Throughout the rounding intervals, \(p_j\ge10^{-6}>e^{-14}\) and
\(1/1200<w_j<0.96\) by substitution, so all keys have their assigned
sign. At \(\sigma D\), dividing by \(e^{12D}\) leaves \(p\) from the first
keys and extra mass at most \(100(0.96)^D+104e^{-12D}<10^{-5}\).
At \(\sigma\), after division by \(e^{12}\), the intended weights
\(1+25w_j=48z_j\) differ from the actual ones in total absolute
value by at most \(56/D+104e^{-12}\), since
\(1-p_j^{1/D}\le14/D\). By the triangle inequality, for positive vectors
\(a,b\), the TV between their normalizations is at most
\(\|a-b\|_1/\|b\|_1\). Apply this with \(b=48z\).
Since \(\TV(z,v)\le1/47\), the mean TV is at most
\[
 \tfrac12\left(10^{-5}+\tfrac1{47}+
          \frac{56/D+104(10/27)^{12}}{48}\right)<0.010709 ,
\]
using \(\exp(1)>27/10\). The construction uses \(208\) positions and a large query range.
\end{proof}

\paragraph{Unequal counts.}
Every symbol occurs since \(Q_{ii}\ge M_{ii}-1-B>0\), but only \(T_{01}\)
enters the moment argument after relabeling. Thus for unequal counts the
bound of \(151{,}552{,}772{,}968\) applies to the symbol paired with query
\(1\) and gives no such guarantee for the other three.
\section{Discussion}
On these 72 windows, no scalar mixture for head 1 in Mini's frozen
second layer meets a \(20\%\) mean output budget, even with compensation.
For head 4 a single scalar head meets the mean budget but misses on 19
windows. Four scalar heads miss once, while a width-four head meets the
budget on all 72.

On the constructed Holmes target at mean row TV \(0.0114\), three heads
with two key orders succeed where even an unlimited mixture sharing
one order fails. With one head
and equal counts, every permutation of \(1,2,3,4\) requires over 151.5
billion positions per symbol, though 52 suffice with free queries
(Proposition~\ref{prop:copycost}). The exact minima are unknown.

\paragraph{Sharing projections across inputs.}
Amsel et al.~\cite{amsel} study how many low-rank heads can approximate
nearest-neighbor selection as the input varies. A single violation here
rules out even parameters chosen for that input alone, while membership
on every input still leaves open whether shared projections exist.
We therefore freeze the projections before evaluation.

The low-rank layer in Kajitsuka and Sato~\cite{kajitsuka} encodes
context for later maps to distinguish tokens. A prescribed routing also
fixes the mass on each key. Related work studies retrieval \cite{yu},
Boolean functions \cite{viswanathan}, sequence maps with extra normalization
or depth \cite{hu} and exact fusion as queries vary \cite{usami}.
Constraining probability rank \cite{sui} differs from constraining score rank.

\paragraph{Open problems.}
For one head the sharp exponent of \(1/\delta\) beyond the equal-size
subset construction remains open, as does the tradeoff between copy
count and score range. For mixtures it would be useful to test exact
membership efficiently in the two nonsemialgebraic regimes and to bound
the head count for a given table as \(L_q(P)\) does for multiplicity
with prescribed queries.

\paragraph{Reproducibility.}
All 55 files in \texttt{anc/} match \texttt{paper/} in \emph{Scalar Attention Audit}
v0.1.1 (Zenodo, DOI~\href{https://doi.org/10.5281/zenodo.25611995}{10.5281/zenodo.25611995}).
The comparison code, fitted projections and per-window results are in
\texttt{controls/}. From \texttt{anc/}, run \texttt{verify\_all.py} for the original
certificates and \texttt{controls/verify.py} for the comparisons and constants
in Appendix~\ref{app:comparison}. Both use the Python standard library.

\clearpage
\appendix
\section{Four scalar heads and one width-four head}\label{app:comparison}
The lowest mean error in Table~\ref{tab:choice} comes from a single
width-four head. To see why neither design can replace the other in
general, group eight positions into four pairs and assign each pair
its own scalar score matrix.
With \(s_h=e_{2h-1}-e_{2h}\), \(Z_h=(\log 17)s_hs_h^\top\),
\(U=\mathbf1\mathbf1^\top/8\) and row softmax \(\sigma\), put
\[
 T=\sigma\Big(\sum_{h=1}^4 Z_h\Big),\qquad
 M=\tfrac14\sum_{h=1}^4\sigma(Z_h)=\tfrac14(T+3U).
\]
Because only one score matrix is active in each row, the other three
contribute uniform rows to \(M\). A width-four head realizes \(T\)
with \(Q=K=\sqrt{2\log 17}\,[s_1,\ldots,s_4]\) and divisor 2, while four
scalar heads with \(q_h=k_h=\sqrt{\log 17}\,s_h\) realize \(M\).
Fix the projected values at \(H=I-U\), with zero bias and no other heads.
In each row the diagonal, partner and each remaining entry are respectively
\((289,1,17)/392\) for \(T\) and \((109,37,41)/392\) for \(M\).
Thus \(\|MH\|_F^2=516/2401\) and \(TH=4MH\), so allowing an output
rescaling would remove the difference.

\paragraph{Approximating \(T\) by scalar mixtures.}
Any convex mixture \(S\) of scalar heads with shared weights, regardless of their number, satisfies \(\operatorname{tr} S\le B_8=25/6\)
by \eqref{eq:harmonic}. Since \((T-S)H=T-S\),
\(\operatorname{tr}(T-S)=\langle H,T-S\rangle_F\). Cauchy--Schwarz gives
\[
 \frac{\|(T-S)H\|_F}{\|TH\|_F}
 \ge\frac{289/49-25/6}{\sqrt7\,\|TH\|_F}
 =\frac{509}{24\sqrt{3612}}>35.28\%.
\]

\paragraph{Approximating \(M\) by one softmax.}
The softmax rank obstruction \cite{yang} concerns log probabilities.
Ganea et al.~\cite[Theorem~1]{ganea} bound approximation error in those
coordinates, and Lee \cite[Appendix~A]{lee} discusses spectral truncation
after centering. To obtain an output bound we must carry this rank
constraint back to the probabilities. For a positive stochastic
\(n\times m\) target \(A\), let \(a=\min A_{ij}\),
\(H_m=I-\mathbf1\mathbf1^\top/m\) and let \(\lambda_j\) be the decreasing
singular values of \((\log A)H_m\), taking logarithms entrywise. Every
single width-\(d\) softmax head \(S\) with no score bias satisfies
\[
 \|A-S\|_F^2\ \ge\ a^2\sum_{j>d}(1-e^{-\lambda_j})^2 .
\]
Indeed, put \(E=\log A-\log S\), \(D=EH_m\) and
\(f(t)=(1-e^{-\sqrt t})^2\). This function is increasing and concave,
since \(f'(t)=e^{-\sqrt t}\int_0^1 e^{-v\sqrt t}\,dv\) decreases.
As \(f(0)=0\), it is also subadditive. Writing \(\mu_j\) for the
singular values of \(D\), we obtain
\[
 \|A-S\|_F^2/a^2\ \ge\ \sum_{i,j} f(E_{ij}^2)
 \ \ge\ \sum_i f(\|D_i\|_2^2)
 \ \ge\ \sum_j f(\mu_j^2).
\]
The first step uses \(|p-s|=\max(p,s)(1-e^{-|\log p-\log s|})\).
The second uses subadditivity and contraction under centering. For the third,
apply Jensen's inequality to the diagonal of \(DD^\top\) in an
orthogonal eigendecomposition, using squared eigenvector entries as
weights. Centering removes row normalizers, so \((\log S)H_m\) has
rank at most \(d\). Adding a rank-\((j-1)\) truncation of \(D\) gives
\(\lambda_{d+j}\le\mu_j\) by best approximation in operator norm.

For \(M\), the four within-pair contrasts have eigenvalue \(\log(109/37)\)
in the symmetric matrix \((\log M)H\). The three mean-zero contrasts between pairs have
the smaller eigenvalue \(L=\log(109\cdot37/41^2)\). Hence for \(d=4\),
\[
 \frac{\|(M-S)H\|_F}{\|MH\|_F}
 \ge\frac{\sqrt3\,(37/392)(1-e^{-L})}{\sqrt{516}/49}
 =\frac{147}{109\sqrt{43}}>20.56\%.
\]
Both output bounds extend to limits by continuity.
\clearpage
\begingroup
\small\raggedright

\endgroup
\end{document}